\documentclass[10pt,twocolumn,letterpaper]{article}

\usepackage{cvpr}              

\usepackage[dvipsnames]{xcolor}

\usepackage{cuted} 

\usepackage{currfile} 

\usepackage{caption} 

\usepackage{xspace}
\newcommand{\paper}{VideoSRC\xspace}  
\usepackage{booktabs}
\usepackage{multirow}
\usepackage{amsmath,amssymb}
\usepackage{siunitx}

\usepackage{tikz}
\usetikzlibrary{arrows.meta}
\newcommand{\figtext}{\small}
\newcommand{\figtextsmall}{\footnotesize}

\definecolor{cvprblue}{rgb}{0.21,0.49,0.74}
\usepackage[pagebackref,breaklinks,colorlinks,allcolors=cvprblue]{hyperref}
\AtBeginDocument{\crefname{section}{Sec.}{Secs.}\Crefname{section}{Section}{Sections}\crefname{figure}{Fig.}{Figs.}\Crefname{figure}{Figure}{Figures}\crefname{table}{Tab.}{Tabs.}\Crefname{table}{Table}{Tables}\crefname{equation}{Eq.}{Eqs.}\Crefname{equation}{Equation}{Equations}}

\def\confName{CVPR}
\def\confYear{2027}

\title{Self-Rendered Conditioning: Video Diffusion Models \\Predict the Depth to Control Their Own Camera}
\author{Ahmed Bourouis$^{1,2}$ \quad Savas Ozkan$^{1}$ \quad Sinan Mutlu$^{1}$ \quad Yi-Zhe Song$^{2}$ \quad Mete Ozay$^{1}$\\
$^1$Samsung R\&D Institute UK \quad $^2$SketchX, CVSSP, University of Surrey\\
{\small Project page: \url{https://ahmedbourouis.github.io/VideoSRC/}}
}
\vspace{-5mm}
\begin{document}
\maketitle
\vspace{-7mm}
\begin{strip}
\centering
\vspace{-16mm}
\begin{tikzpicture}
\node[anchor=south west,inner sep=0pt,outer sep=0.2pt,minimum width=\linewidth] (img) at (0,0) {\phantom{\resizebox{\linewidth}{!}{\rule{196094951sp}{89002504sp}}}};
\begin{scope}[x={(img.south east)},y={(img.north west)}]
\begin{scope}[x={([xshift=-0.4pt]img.south east)},y={([yshift=-0.4pt]img.north west)},shift={(0.2pt,0.2pt)}]
\node[anchor=south west,inner sep=0pt,outer sep=0pt] at (0.0000000,0.7213599) {\includegraphics[width=0.1774572\linewidth,height=0.1023147\linewidth]{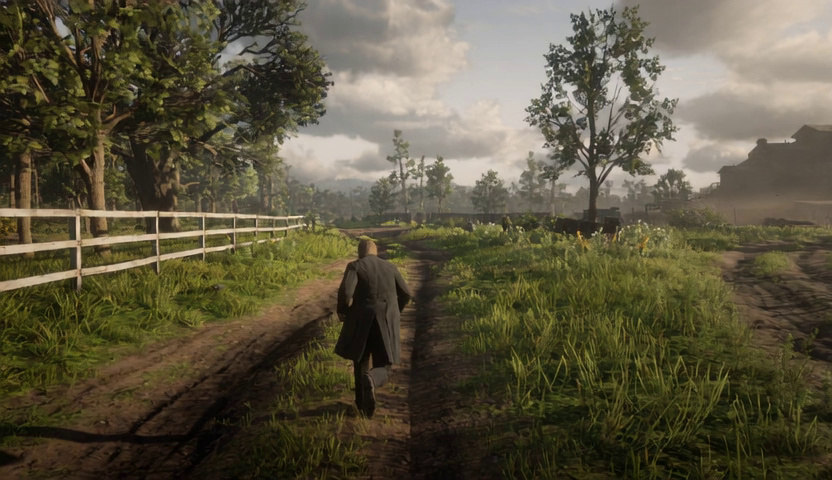}};
\node[anchor=south west,inner sep=0pt,outer sep=0pt] at (0.0000000,0.4870658) {\includegraphics[width=0.1774572\linewidth,height=0.1023147\linewidth]{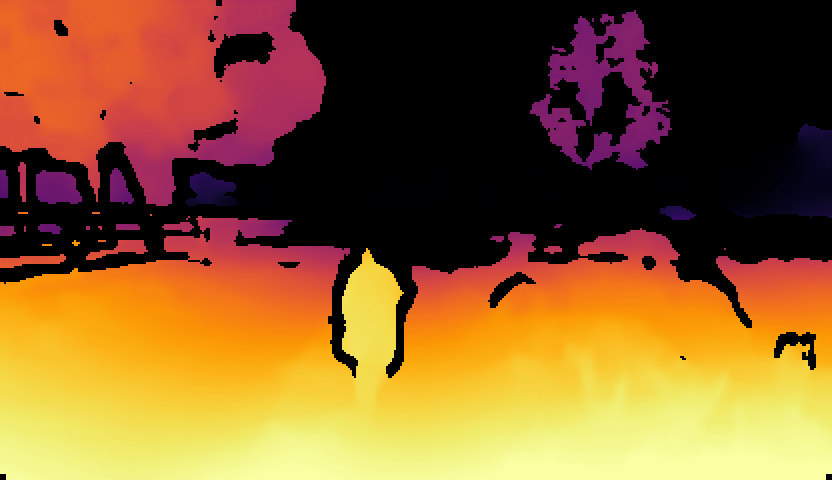}};
\node[anchor=south west,inner sep=0pt,outer sep=0pt] at (0.1814827,0.7701404) {\includegraphics[width=0.0922509\linewidth,height=0.0801744\linewidth]{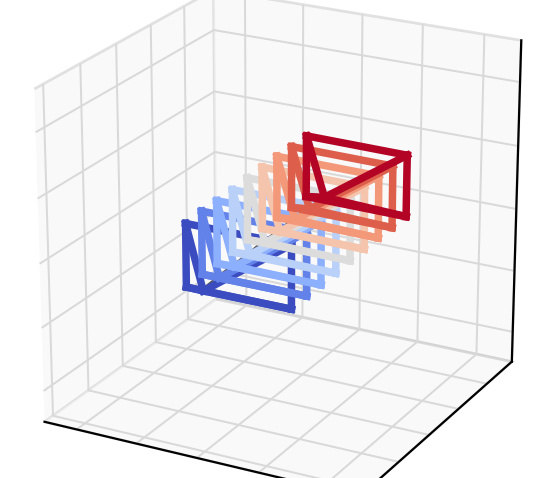}};
\node[anchor=south west,inner sep=0pt,outer sep=0pt] at (0.2777591,0.7213599) {\includegraphics[width=0.1774572\linewidth,height=0.1023147\linewidth]{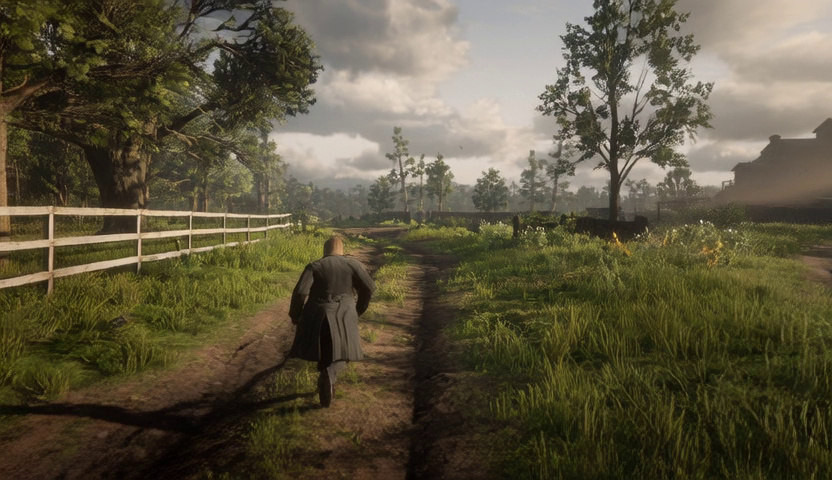}};
\node[anchor=south west,inner sep=0pt,outer sep=0pt] at (0.4595773,0.7213599) {\includegraphics[width=0.1774572\linewidth,height=0.1023147\linewidth]{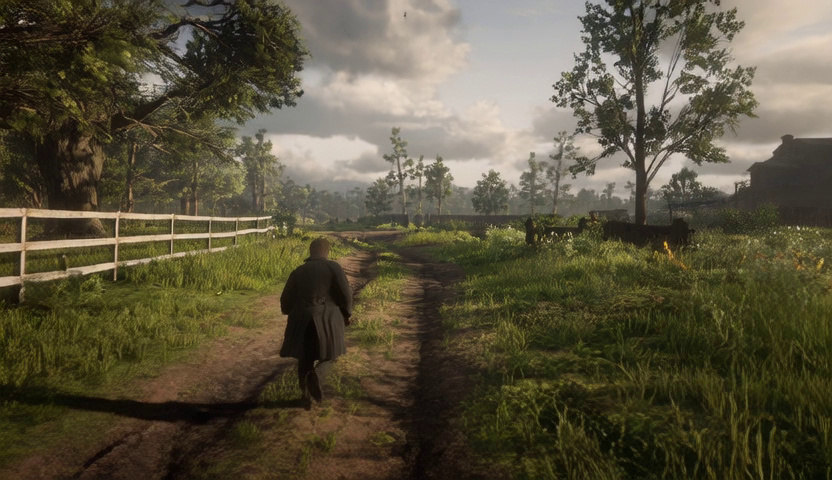}};
\node[anchor=south west,inner sep=0pt,outer sep=0pt] at (0.6410600,0.7213599) {\includegraphics[width=0.1774572\linewidth,height=0.1023147\linewidth]{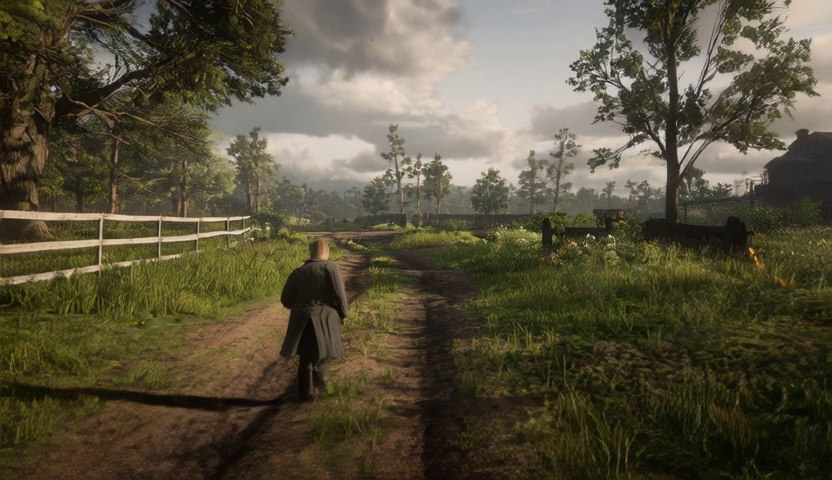}};
\node[anchor=south west,inner sep=0pt,outer sep=0pt] at (0.8225428,0.7213599) {\includegraphics[width=0.1774572\linewidth,height=0.1023147\linewidth]{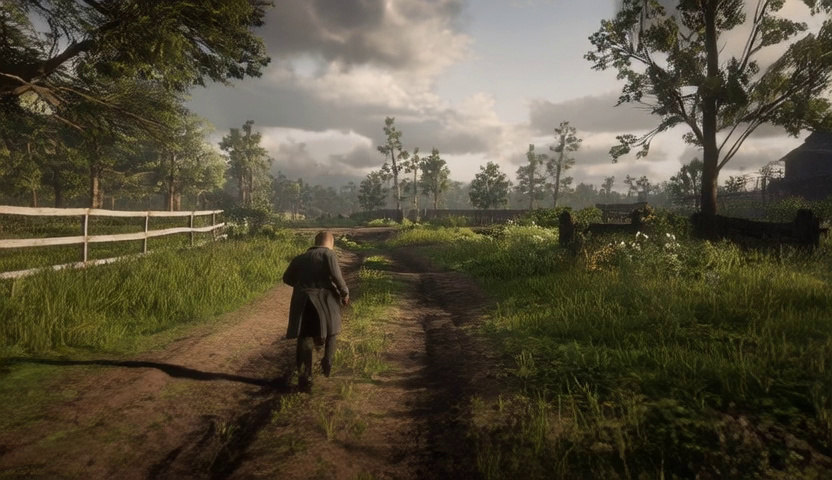}};
\node[anchor=south west,inner sep=0pt,outer sep=0pt] at (0.1814827,0.5358463) {\includegraphics[width=0.0922509\linewidth,height=0.0801744\linewidth]{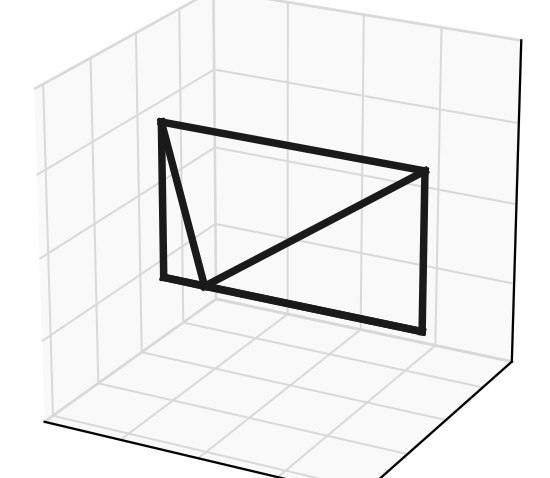}};
\node[anchor=south west,inner sep=0pt,outer sep=0pt] at (0.2777591,0.4870658) {\includegraphics[width=0.1774572\linewidth,height=0.1023147\linewidth]{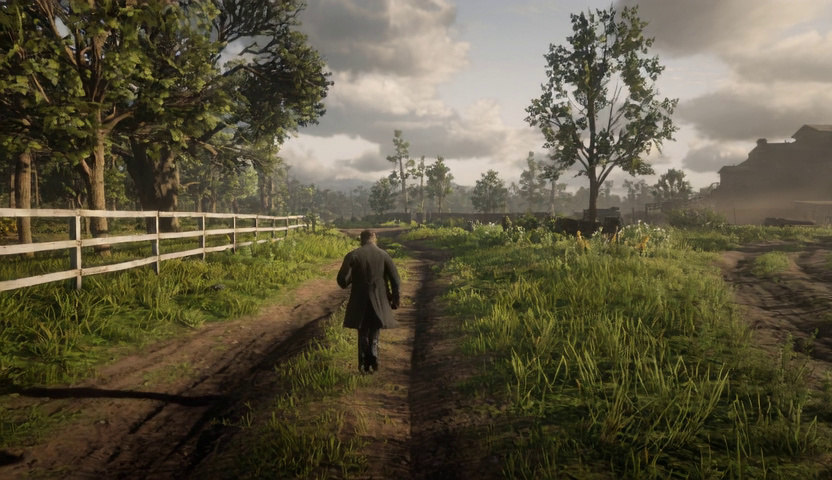}};
\node[anchor=south west,inner sep=0pt,outer sep=0pt] at (0.4595773,0.4870658) {\includegraphics[width=0.1774572\linewidth,height=0.1023147\linewidth]{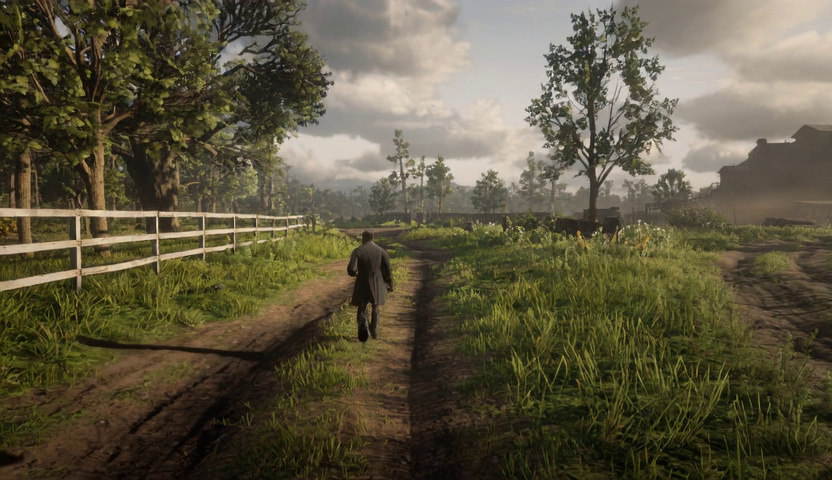}};
\node[anchor=south west,inner sep=0pt,outer sep=0pt] at (0.6410600,0.4870658) {\includegraphics[width=0.1774572\linewidth,height=0.1023147\linewidth]{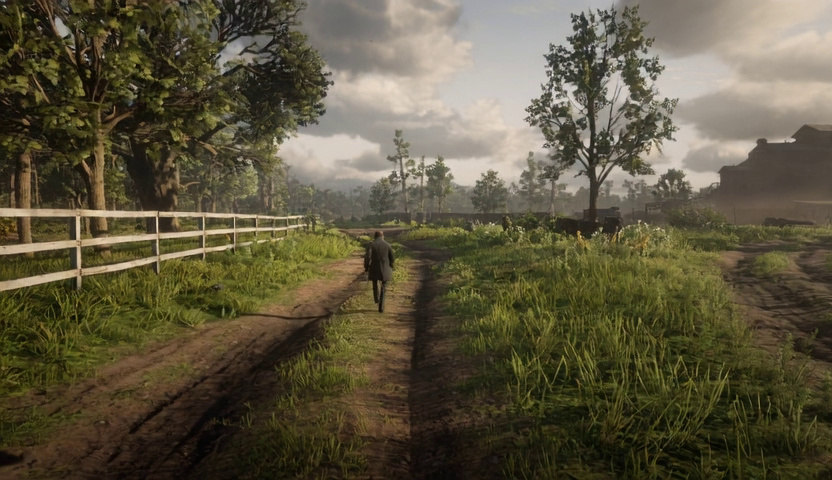}};
\node[anchor=south west,inner sep=0pt,outer sep=0pt] at (0.8225428,0.4870658) {\includegraphics[width=0.1774572\linewidth,height=0.1023147\linewidth]{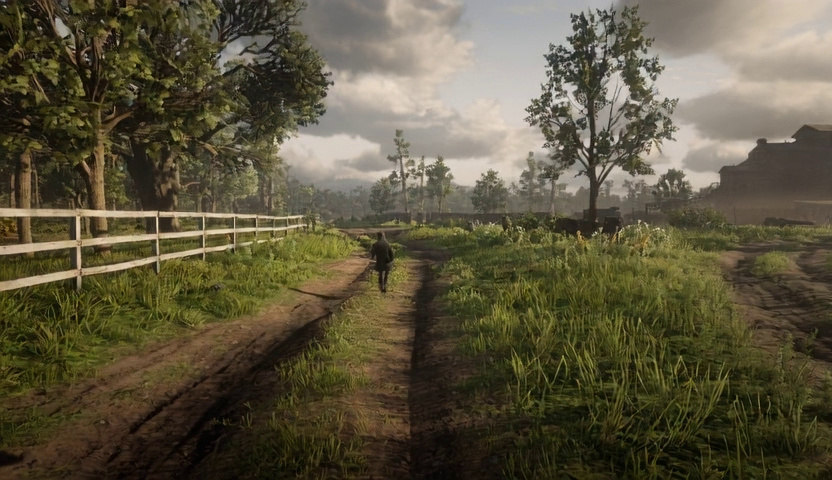}};
\node[anchor=south west,inner sep=0pt,outer sep=0pt] at (0.0000000,0.2342942) {\includegraphics[width=0.1774572\linewidth,height=0.1023147\linewidth]{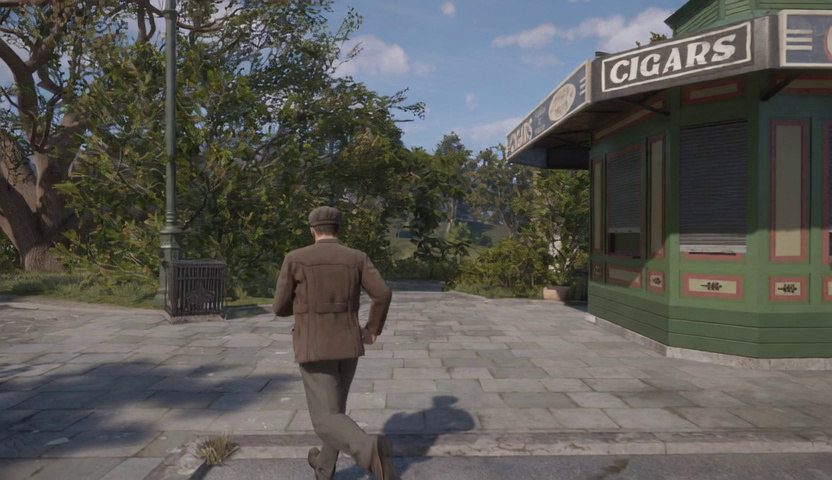}};
\node[anchor=south west,inner sep=0pt,outer sep=0pt] at (0.0000000,0.0000000) {\includegraphics[width=0.1774572\linewidth,height=0.1023147\linewidth]{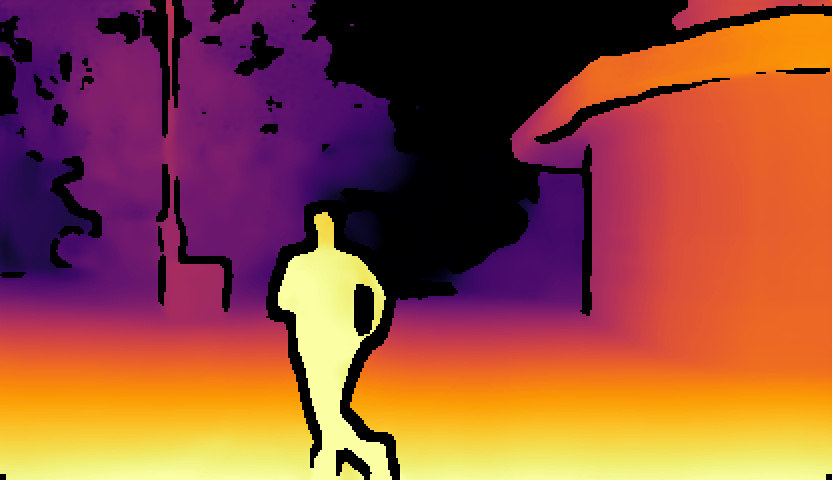}};
\node[anchor=south west,inner sep=0pt,outer sep=0pt] at (0.1814827,0.2830746) {\includegraphics[width=0.0922509\linewidth,height=0.0801744\linewidth]{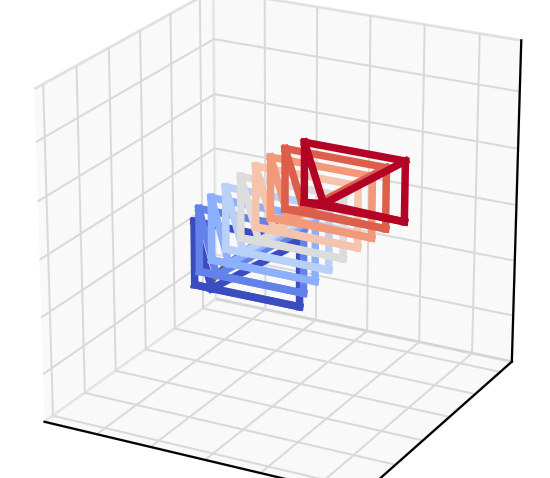}};
\node[anchor=south west,inner sep=0pt,outer sep=0pt] at (0.2777591,0.2342942) {\includegraphics[width=0.1774572\linewidth,height=0.1023147\linewidth]{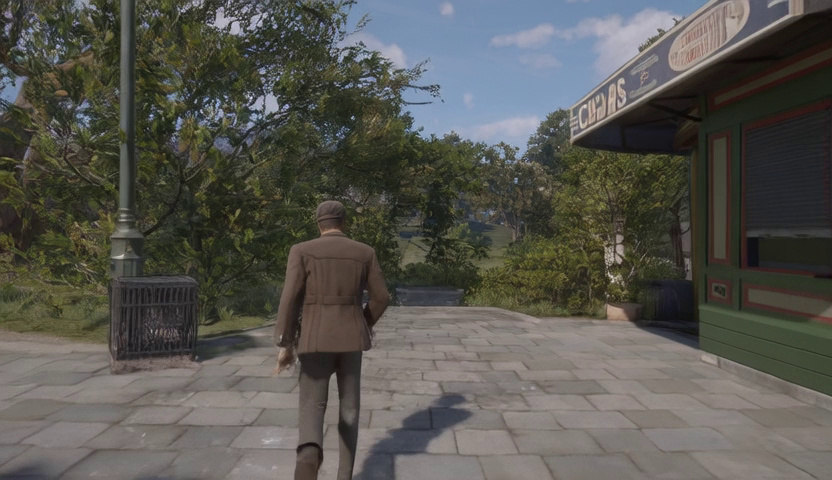}};
\node[anchor=south west,inner sep=0pt,outer sep=0pt] at (0.4595773,0.2342942) {\includegraphics[width=0.1774572\linewidth,height=0.1023147\linewidth]{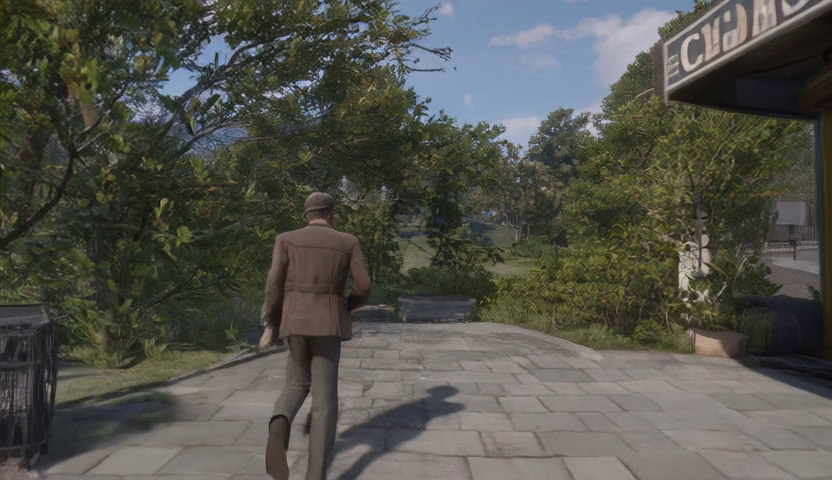}};
\node[anchor=south west,inner sep=0pt,outer sep=0pt] at (0.6410600,0.2342942) {\includegraphics[width=0.1774572\linewidth,height=0.1023147\linewidth]{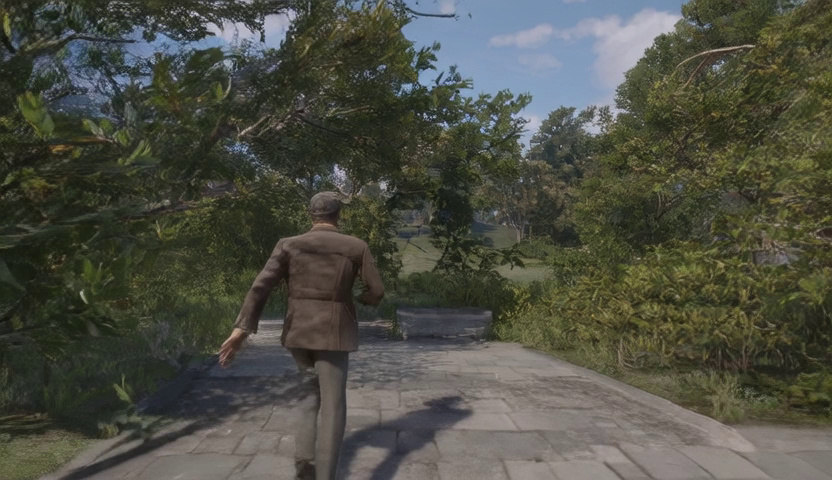}};
\node[anchor=south west,inner sep=0pt,outer sep=0pt] at (0.8225428,0.2342942) {\includegraphics[width=0.1774572\linewidth,height=0.1023147\linewidth]{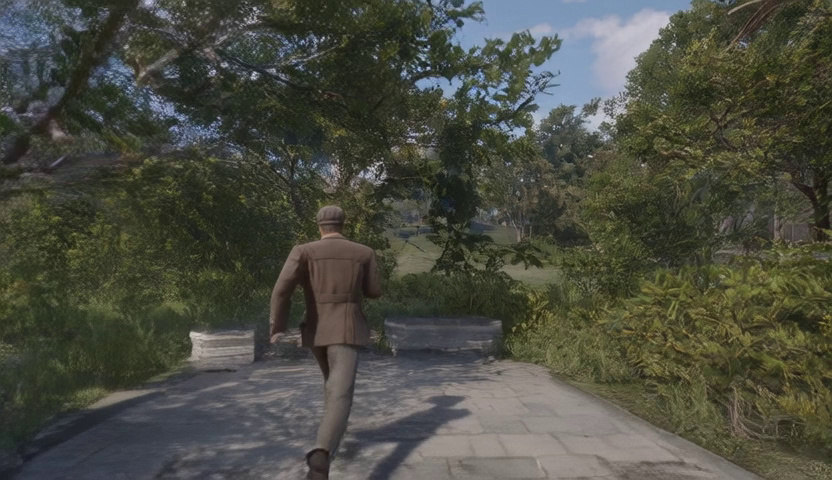}};
\node[anchor=south west,inner sep=0pt,outer sep=0pt] at (0.1814827,0.0487805) {\includegraphics[width=0.0922509\linewidth,height=0.0801744\linewidth]{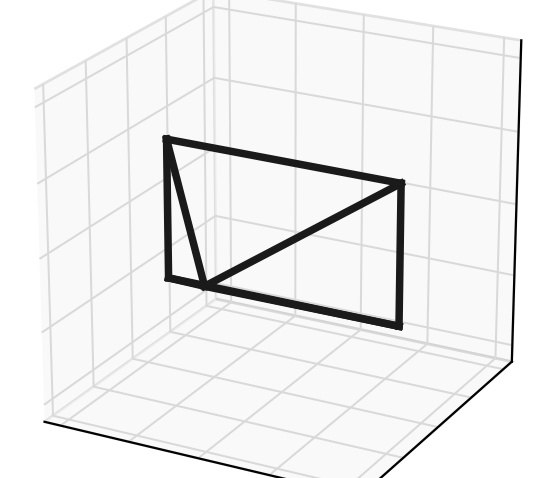}};
\node[anchor=south west,inner sep=0pt,outer sep=0pt] at (0.2777591,0.0000000) {\includegraphics[width=0.1774572\linewidth,height=0.1023147\linewidth]{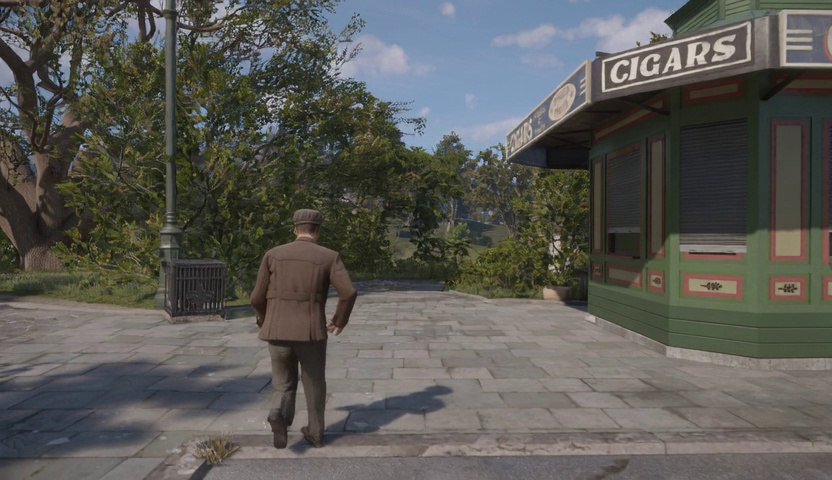}};
\node[anchor=south west,inner sep=0pt,outer sep=0pt] at (0.4595773,0.0000000) {\includegraphics[width=0.1774572\linewidth,height=0.1023147\linewidth]{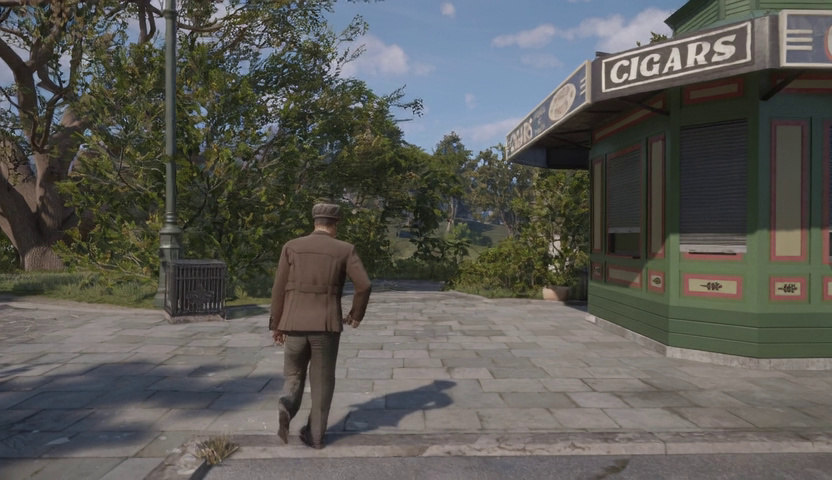}};
\node[anchor=south west,inner sep=0pt,outer sep=0pt] at (0.6410600,0.0000000) {\includegraphics[width=0.1774572\linewidth,height=0.1023147\linewidth]{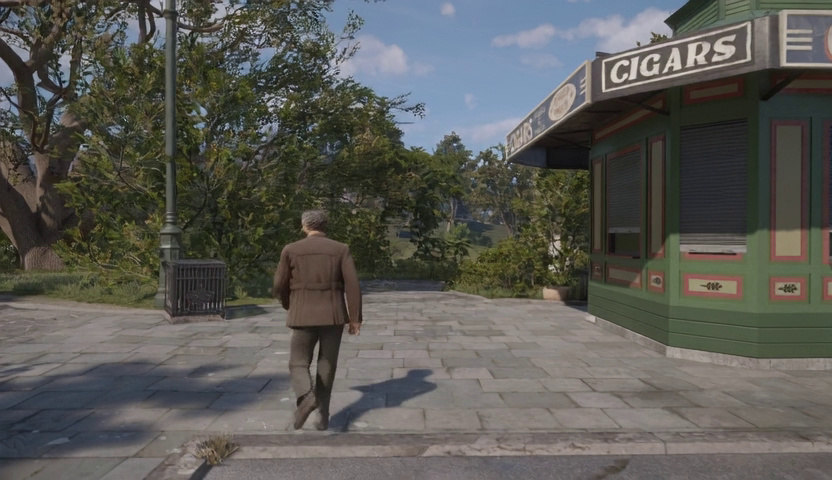}};
\node[anchor=south west,inner sep=0pt,outer sep=0pt] at (0.8225428,0.0000000) {\includegraphics[width=0.1774572\linewidth,height=0.1023147\linewidth]{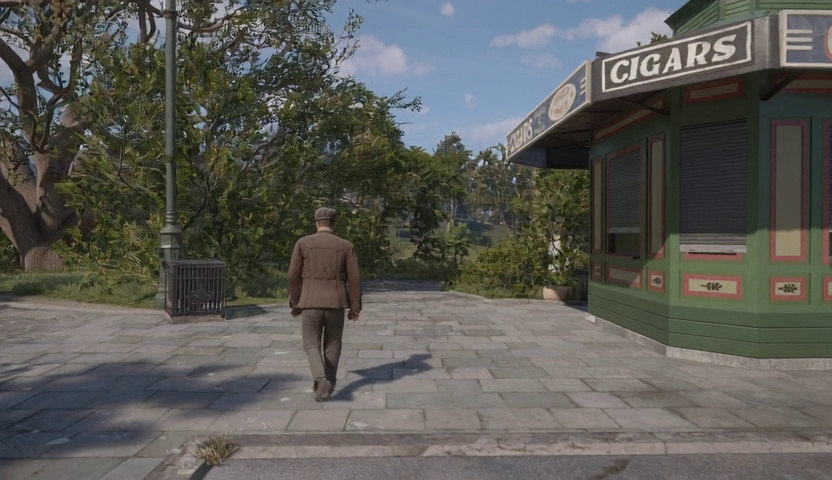}};
\end{scope}

\node[font=\figtext,inner sep=0pt] at (0.2277,0.9778) {Camera};
\node[font=\figtext,inner sep=0pt] at (0.6389,0.9778) {Generated video};
\draw[line width=0.4pt] (0.2819,0.9778) -- (0.5665,0.9778);
\draw[line width=0.4pt,-{Latex[length=3pt]}] (0.7114,0.9778) -- (0.9980,0.9778);
\node[font=\figtext,inner sep=0pt] at (0.2277,0.7456) {moving};
\node[font=\figtext,inner sep=0pt] at (0.2277,0.5111) {still};
\node[font=\figtext,inner sep=0pt] at (0.2277,0.2589) {moving};
\node[font=\figtext,inner sep=0pt] at (0.2277,0.0244) {still};

\end{scope}
\end{tikzpicture}
\captionsetup{hypcap=false}
\vspace{-6mm}
\captionof{figure}{\textbf{Camera control from one image} on dynamic scenes. \paper receives the input image (left) and the requested camera, and predicts the depth that controls the camera (below the image). The input image is lifted to a point cloud with this depth and rendered along the requested camera path. \emph{Moving}: the camera travels forward with the character, along the fence (top) and past the kiosk (bottom). \emph{Still}: the fence and the kiosk stay in place while the character walks away.
}
\captionsetup{hypcap=true}
\label{fig:teaser}%
\vspace{-2mm}
\end{strip}
\begin{abstract}
Camera-controlled image-to-video generation must follow a target camera trajectory while the objects in the scene keep moving. The most accurate methods render the first frame along the trajectory with depth from an external estimator. This depth is not in the units of the trajectory, so its scale has to be estimated for every clip, and it renders moving objects as if they were static. We show that the estimator is not needed: the adapters that steer the camera of a video diffusion transformer (DiT) already encode the geometry of the scene, so the DiT can predict the depth that controls its own camera. In Video Self-Rendered Conditioning (\paper), a lightweight head reads depth through these adapters, the first frame is rendered along the trajectory with this depth, and the rendered frames return to the same DiT through its inpainting input. Camera control and depth share one representation. Compared to a depth head on the frozen DiT, reading depth through the adapters reduces the rotation error by 11\% before they receive any depth supervision, and supervising depth through them reduces the depth error by 41\%. The known cameras of the training videos fix the unit of depth, so no scale is estimated at inference, and both the camera's distance and the generated frames are closer to the real clip than with an external estimator.
Moving objects are masked out of the rendered frames during training and inference, so that the DiT generates their motion. On four benchmarks, \paper{} reduces the rotation error compared to SCoPE-14B by more than 65\%, 
attains the best visual quality and a higher consistency with the target cameras than every baseline, and holds a static camera while the objects keep moving.
\end{abstract}
\vspace{-5mm}
\section{Introduction}
\label{sec:intro}

\begin{figure*}[t]
\centering
\begin{tikzpicture}
\node[anchor=south west,inner sep=0pt,outer sep=0.2pt,minimum width=\linewidth] (img) at (0,0) {\phantom{\resizebox{\linewidth}{!}{\rule{196094951sp}{76175093sp}}}};
\begin{scope}[x={(img.south east)},y={(img.north west)}]
\input{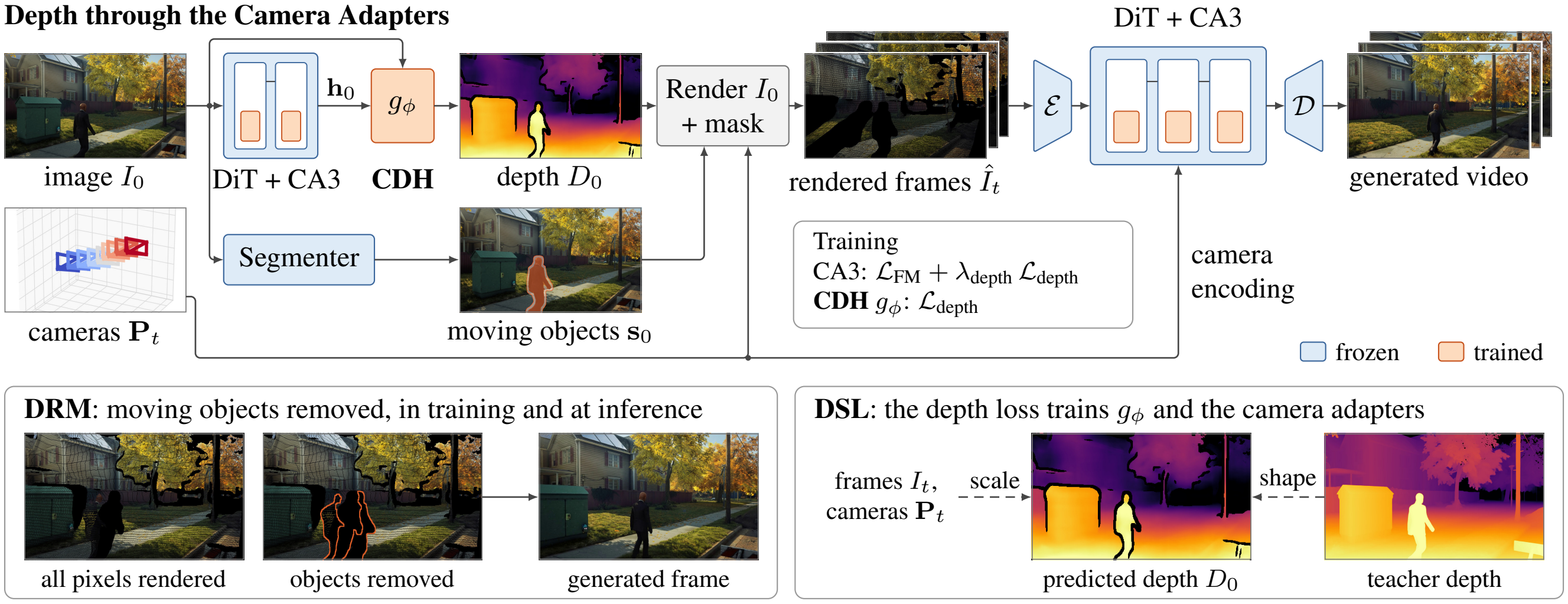}
\definecolor{mfrz}{RGB}{222,235,247}\definecolor{mfrzd}{RGB}{58,102,156}\definecolor{mtrn}{RGB}{253,219,190}\definecolor{mtrnd}{RGB}{200,84,30}\definecolor{mop}{RGB}{242,242,242}\definecolor{mline}{RGB}{70,70,70}\definecolor{mobj}{RGB}{225,96,40}
\draw[line width=0.5pt,draw=mline,-{Latex[length=3.2pt,width=2.6pt]}] (0.1167,0.8149) -- (0.1409,0.8149);
\draw[line width=0.4pt,draw=mfrzd,fill=mfrz,rounded corners=1.5pt] (0.1409,0.9016) rectangle (0.2012,0.7282);
\draw[line width=0.35pt,draw=mfrzd,fill=white,rounded corners=1pt] (0.1479,0.8860) rectangle (0.1680,0.7437);
\draw[line width=0.35pt,draw=mtrnd,fill=mtrn,rounded corners=0.8pt] (0.1519,0.8059) rectangle (0.1640,0.7567);
\draw[line width=0.4pt,draw=mline] (0.1680,0.8549) -- (0.1741,0.8549);
\draw[line width=0.35pt,draw=mfrzd,fill=white,rounded corners=1pt] (0.1741,0.8860) rectangle (0.1942,0.7437);
\draw[line width=0.35pt,draw=mtrnd,fill=mtrn,rounded corners=0.8pt] (0.1781,0.8059) rectangle (0.1902,0.7567);
\draw[line width=0.5pt,draw=mline,-{Latex[length=3.2pt,width=2.6pt]}] (0.2012,0.8149) -- (0.2355,0.8149);
\node[font=\figtextsmall,inner sep=0pt,anchor=center] at (0.2163,0.8434) {$\mathbf{h}_0$};
\draw[line width=0.4pt,draw=mtrnd,fill=mtrn,rounded corners=1.5pt] (0.2355,0.8756) rectangle (0.2757,0.7541);
\node[font=\figtext,inner sep=0pt,anchor=center,align=center] at (0.2556,0.8149) {$g_\phi$};
\draw[line width=0.5pt,draw=mline,-{Latex[length=3.2pt,width=2.6pt]}] (0.2757,0.8149) -- (0.2918,0.8149);
\fill[mline] (0.1318,0.8149) circle (0.9pt);
\draw[line width=0.5pt,draw=mline,-{Latex[length=3.2pt,width=2.6pt]},rounded corners=1.5pt] (0.1318,0.8149) -- (0.1318,0.9249) -- (0.2556,0.9249) -- (0.2556,0.8756);
\node[font=\figtext,inner sep=0pt,anchor=center] at (0.0584,0.6945) {image $I_0$};
\node[font=\figtext,inner sep=0pt,anchor=center] at (0.3502,0.6945) {depth $D_0$};
\node[font=\figtext,inner sep=0pt,anchor=west] at (0.0000,0.9611) {\textbf{Depth through the Camera Adapters}};
\draw[line width=0.5pt,draw=mline,-{Latex[length=3.2pt,width=2.6pt]}] (0.4085,0.8149) -- (0.4186,0.8149);
\draw[line width=0.4pt,draw=black!55,fill=mop,rounded corners=1.5pt] (0.4186,0.8808) rectangle (0.5031,0.7489);
\node[font=\figtext,inner sep=0pt,anchor=center,align=center] at (0.4609,0.8149) {Render $I_0$\\+ mask};
\draw[line width=0.5pt,draw=mline,-{Latex[length=3.2pt,width=2.6pt]}] (0.5031,0.8149) -- (0.5132,0.8149);
\node[font=\figtext,inner sep=0pt,anchor=center] at (0.5715,0.6945) {rendered frames $\hat{I}_t$};
\draw[line width=0.5pt,draw=mline,-{Latex[length=3.2pt,width=2.6pt]}] (0.6440,0.8149) -- (0.6601,0.8149);
\draw[line width=0.4pt,draw=mfrzd,fill=mfrz,rounded corners=0.8pt] (0.6601,0.8912) -- (0.6842,0.8576) -- (0.6842,0.7721) -- (0.6601,0.7385) -- cycle;
\node[font=\figtext,inner sep=0pt,anchor=center] at (0.6722,0.8149) {$\mathcal{E}$};
\draw[line width=0.5pt,draw=mline,-{Latex[length=3.2pt,width=2.6pt]}] (0.6842,0.8149) -- (0.6963,0.8149);
\draw[line width=0.4pt,draw=mfrzd,fill=mfrz,rounded corners=1.5pt] (0.6963,0.9119) rectangle (0.8090,0.7178);
\draw[line width=0.35pt,draw=mfrzd,fill=white,rounded corners=1pt] (0.7064,0.8912) rectangle (0.7325,0.7385);
\draw[line width=0.35pt,draw=mtrnd,fill=mtrn,rounded corners=0.8pt] (0.7114,0.8059) rectangle (0.7275,0.7541);
\draw[line width=0.4pt,draw=mline] (0.7325,0.8549) -- (0.7396,0.8549);
\draw[line width=0.35pt,draw=mfrzd,fill=white,rounded corners=1pt] (0.7396,0.8912) rectangle (0.7657,0.7385);
\draw[line width=0.35pt,draw=mtrnd,fill=mtrn,rounded corners=0.8pt] (0.7446,0.8059) rectangle (0.7607,0.7541);
\draw[line width=0.4pt,draw=mline] (0.7657,0.8549) -- (0.7728,0.8549);
\draw[line width=0.35pt,draw=mfrzd,fill=white,rounded corners=1pt] (0.7728,0.8912) rectangle (0.7990,0.7385);
\draw[line width=0.35pt,draw=mtrnd,fill=mtrn,rounded corners=0.8pt] (0.7778,0.8059) rectangle (0.7939,0.7541);
\node[font=\figtext,inner sep=0pt,anchor=center] at (0.7527,0.9611) {DiT + CA3};
\draw[line width=0.5pt,draw=mline,-{Latex[length=3.2pt,width=2.6pt]}] (0.8090,0.8149) -- (0.8211,0.8149);
\draw[line width=0.4pt,draw=mfrzd,fill=mfrz,rounded corners=0.8pt] (0.8211,0.8576) -- (0.8452,0.8912) -- (0.8452,0.7385) -- (0.8211,0.7721) -- cycle;
\node[font=\figtext,inner sep=0pt,anchor=center] at (0.8332,0.8149) {$\mathcal{D}$};
\draw[line width=0.5pt,draw=mline,-{Latex[length=3.2pt,width=2.6pt]}] (0.8452,0.8149) -- (0.8613,0.8149);
\node[font=\figtext,inner sep=0pt,anchor=center] at (0.9197,0.6945) {generated video};
\node[font=\figtext,inner sep=0pt,anchor=center] at (0.0584,0.4408) {cameras $\mathbf{P}_t$};
\draw[line width=0.5pt,draw=mline,-{Latex[length=3.2pt,width=2.6pt]},rounded corners=1.5pt] (0.1318,0.8149) -- (0.1318,0.5612) -- (0.1409,0.5612);
\draw[line width=0.4pt,draw=mfrzd,fill=mfrz,rounded corners=1.5pt] (0.1409,0.6026) rectangle (0.2375,0.5197);
\node[font=\figtext,inner sep=0pt,anchor=center,align=center] at (0.1892,0.5612) {Segmenter};
\draw[line width=0.5pt,draw=mline,-{Latex[length=3.2pt,width=2.6pt]}] (0.2375,0.5612) -- (0.2918,0.5612);
\node[font=\figtext,inner sep=0pt,anchor=center] at (0.3502,0.4408) {moving objects $\mathbf{s}_0$};
\draw[line width=0.5pt,draw=mline,-{Latex[length=3.2pt,width=2.6pt]},rounded corners=1.5pt] (0.4085,0.5612) -- (0.4488,0.5612) -- (0.4488,0.7489);
\draw[line width=0.5pt,draw=mline,-{Latex[length=3.2pt,width=2.6pt]},rounded corners=1.5pt] (0.1167,0.5004) -- (0.1228,0.5004) -- (0.1228,0.3994) -- (0.4770,0.3994) -- (0.4770,0.7489);
\fill[mline] (0.4770,0.3994) circle (0.9pt);
\draw[line width=0.5pt,draw=mline,-{Latex[length=3.2pt,width=2.6pt]},rounded corners=1.5pt] (0.4770,0.3994) -- (0.7527,0.3994) -- (0.7527,0.7178);
\node[font=\figtext,inner sep=0pt,anchor=west,align=left] at (0.7607,0.5327) {camera\\encoding};
\draw[line width=0.4pt,draw=mfrzd,fill=mfrz,rounded corners=1pt] (0.8310,0.4253) rectangle (0.8471,0.3942);
\node[font=\figtextsmall,inner sep=0pt,anchor=west] at (0.8531,0.4097) {frozen};
\draw[line width=0.4pt,draw=mtrnd,fill=mtrn,rounded corners=1pt] (0.9195,0.4253) rectangle (0.9356,0.3942);
\node[font=\figtextsmall,inner sep=0pt,anchor=west] at (0.9416,0.4097) {trained};
\draw[line width=0.4pt,draw=black!40,rounded corners=3pt] (0.5061,0.6247) rectangle (0.7235,0.4485);
\node[font=\figtextsmall,inner sep=0pt,anchor=west,align=left] at (0.5182,0.5366) {Training\\CA3: $\mathcal{L}_{\text{FM}} + \lambda_{\text{depth}}\,\mathcal{L}_{\text{depth}}$\\\textbf{CDH} $g_\phi$: $\mathcal{L}_{\text{depth}}$};
\draw[line width=0.4pt,draw=black!40,rounded corners=3pt] (0.0006,0.3523) rectangle (0.4957,0.0026);
\node[font=\figtext,inner sep=0pt,anchor=west] at (0.0127,0.3109) {\textbf{DRM}: moving objects removed, in training and at inference};
\node[font=\figtextsmall,inner sep=0pt,anchor=center] at (0.0831,0.0317) {all pixels rendered};
\node[font=\figtextsmall,inner sep=0pt,anchor=center] at (0.2361,0.0317) {objects removed};
\draw[line width=0.5pt,draw=mline,-{Latex[length=3.2pt,width=2.6pt]}] (0.3065,0.1700) -- (0.3427,0.1700);
\node[font=\figtextsmall,inner sep=0pt,anchor=center] at (0.4132,0.0317) {generated frame};
\draw[line width=0.4pt,draw=black!40,rounded corners=3pt] (0.5071,0.3523) rectangle (0.9994,0.0026);
\node[font=\figtext,inner sep=0pt,anchor=west] at (0.5192,0.3109) {\textbf{DSL}: the depth loss trains $g_\phi$ and the camera adapters};
\node[font=\figtextsmall,inner sep=0pt,anchor=center,align=center] at (0.5655,0.1700) {frames $I_t$,\\cameras $\mathbf{P}_t$};
\draw[line width=0.5pt,draw=mline,-{Latex[length=3.2pt,width=2.6pt]},densely dashed] (0.6118,0.1700) -- (0.6587,0.1700);
\node[font=\figtextsmall,inner sep=0pt,anchor=center] at (0.6352,0.1985) {scale};
\node[font=\figtextsmall,inner sep=0pt,anchor=center] at (0.7291,0.0317) {predicted depth $D_0$};
\draw[line width=0.5pt,draw=mline,-{Latex[length=3.2pt,width=2.6pt]},densely dashed] (0.8464,0.1700) -- (0.7996,0.1700);
\node[font=\figtextsmall,inner sep=0pt,anchor=center] at (0.8230,0.1985) {shape};
\node[font=\figtextsmall,inner sep=0pt,anchor=center] at (0.9169,0.0317) {teacher depth};
\node[font=\figtext,inner sep=0pt,anchor=center] at (0.2556,0.6945) {\textbf{CDH}};
\node[font=\figtext,inner sep=0pt,anchor=center] at (0.175,0.6945) {DiT + CA3};
\end{scope}
\end{tikzpicture}
\caption{\textbf{Method overview.} One pass of the frozen video DiT with its camera adapters gives the first-frame tokens $\mathbf{h}_0$, from which the Camera-Aware Depth Head (CDH) predicts the depth $D_0$. The first frame is rendered along the target cameras, and Dynamic-Region Masking (DRM) removes the moving objects from the rendered frames. The same DiT then generates the video from the rendered frames. The Depth Supervision Loss (DSL) trains both the CDH and the camera adapters jointly with the video flow matching loss.}
\label{fig:method}
\vspace{-5mm}
\end{figure*}

Consider a single photograph of a street, and a camera that moves forward through it while a pedestrian walks on the side. In a correct video, the buildings slide past at a rate set by their distance to the camera, and the pedestrian keeps walking (\cref{fig:method}). Following the camera therefore requires two things: where every pixel of the image lies in 3D, in the units of the camera trajectory, and which pixels belong to objects that move on their own.

Nowadays, camera-controlled video models obtain neither from themselves. Models that take the trajectory as a conditioning signal~\cite{wang2024motionctrl,he2025cameractrl,bahmani2025ac3d,he2025cameractrl2,yin2026scope} leave the geometry implicit, and the camera of the strongest released model~\cite{yin2026scope} drifts when it is asked to stay still. Rendering-based models~\cite{yu2024viewcrafter,ren2025gen3c,wang2026epic,cao2025uni3c} are the most accurate, because they lift the first frame into a point cloud and render it along the trajectory. However, they borrow the depth from an external estimator. Such an estimator does not know the units of the trajectory, so a scale has to be estimated for every clip, and it lifts the pedestrian together with the street, so the pedestrian is rendered as a static object. Meanwhile, video diffusion models are known to encode 3D structure in their features~\cite{huang2512much,jin2026crepe}, and the adapters that teach such a model to follow a camera have to relate the pixels of the scene across views, which they cannot do without its geometry. This raises the question:
\vspace{-2mm}
\begin{quote}
\textit{Do the adapters that steer the camera of a video diffusion transformer already encode the depth of the scene, and can this depth control the camera while the scene keeps moving?}
\end{quote}
\vspace{-2mm}

We show that they do. In \emph{Video Self-Rendered Conditioning} (\paper), this depth is read through the camera adapters of the DiT by a lightweight head, the first frame is rendered along the target trajectory with it, and the rendered frames return to the same DiT through its inpainting input. A depth head on the DiT alone does not make this loop work. Three challenges remain: 
\textbf{(i)~Depth:} The DiT has no depth output, and a head on its frozen features gives a less accurate depth (\cref{tab:ablation}). The adapters are first trained to follow the camera. We read the depth through them instead, and then send the depth loss back into them, so that one set of adapters learns camera control and depth.
\textbf{(ii)~Scale:} Depth from a single image has no unit, whereas rendering needs depth in the units of the trajectory. Our intuition is that the training videos already contain the answer: their cameras are known, and only a depth in the units of those cameras explains how the pixels move from one frame to the next. A reprojection loss therefore fixes the scale, and a monocular teacher supplies only the shape, not the scale, and only during training.
\textbf{(iii)~Moving objects:} An inpainting model copies the pixels it is given, so a rendered pedestrian is a frozen pedestrian. We remove the moving objects from the rendered frames, during training as well as inference. The rendered frames then constrain the static scene only, and the DiT learns that the masked region is where the object keeps moving. Under a static camera every rendered frame is the first frame without its moving objects, so the model is given the background and generates only the moving objects.

The evidence supports each step. The adapters trained for camera control alone, and never for depth, already give a lower depth error than the frozen DiT's features, and rendering with this depth in turn reduces the rotation error by 11\%. Supervising depth through the same adapters brings the depth error 41\% below that of the frozen DiT at the same camera accuracy, so one set of adapters serves both camera control and depth (\cref{tab:ablation}). The scale needs no estimation either: the predicted depth is closer to the scale fitted to the cameras of each clip, and to ground-truth depth, than that of an external estimator (\cref{tab:scale}). The generated camera travels closer to the distance of the real clip. On four public benchmarks, \paper{} reduces the rotation error compared to SCoPE-14B~\cite{yin2026scope} by more than 65\%, and it matches the rotation accuracy of Uni3C~\cite{cao2025uni3c}, the most accurate rendering-based model, on three of them without an external depth estimator, with the best visual quality and a higher consistency with the target cameras than every baseline (\cref{tab:camera,tab:quality,tab:consistency}). It is also the only method that holds a static camera in every clip while the objects keep moving (\cref{tab:still}).

Our contributions are: (i)~\paper, the first rendering-based camera control whose depth comes from the video DiT's own camera adapters; (ii)~One representation for the camera control and depth: the Camera-Aware Depth Head (CDH) reads depth through the camera adapters and the Depth Supervision Loss (DSL) trains the same adapters, in the units of the camera trajectory; and (iii)~Dynamic-Region Masking (DRM) in training and inference, which decouples camera motion from object motion.
\section{Related Work}
\label{sec:related}

\noindent\textbf{Camera-Controlled Video Generation}
MotionCtrl~\cite{wang2024motionctrl} and CameraCtrl~\cite{he2025cameractrl} inject the camera trajectory, as pose vectors or per-pixel Pl\"ucker rays, into a pretrained video diffusion model. Later methods refine how the camera enters the attention: PRoPE~\cite{li2026cameras} and UCPE~\cite{zhang2026unified} encode the relative camera geometry between tokens, and SCoPE~\cite{yin2026scope} ties every token to its viewing ray. AC3D~\cite{bahmani2025ac3d} and CameraCtrl~II~\cite{he2025cameractrl2} observe that camera training suppresses the motion of the scene, and address it mainly with training data. In all these methods, the model has to infer the scene geometry from the trajectory alone. We adopt the camera attention adapters of S2MV~\cite{bourouis2026geometrically} and provide the geometry explicitly, through rendered frames.

\noindent\textbf{Rendering-Based Camera Control}
ViewCrafter~\cite{yu2024viewcrafter} and Gen3C~\cite{ren2025gen3c} lift the input into a point cloud with an external depth or point-map estimator, render it along the camera trajectory and let a video diffusion model complete the result. Uni3C~\cite{cao2025uni3c}, Voyager~\cite{huang2025voyager} and the concurrent Hierarchical Diffusion~\cite{chen2026hierarchical} follow the same design, and DepthDirector~\cite{chen2026beyond} notes that the errors of the estimator are baked into the rendered frames. The estimator's depth is not in the units of the camera trajectory, so a scale has to be estimated on every clip. In dynamic scenes, the rendered frames also contain the moving objects. Uni3C keeps them, and reports that masking people out of the point cloud reduces camera accuracy. EPiC~\cite{wang2026epic} excludes them at inference only, FloVD~\cite{jin2025flovd} segments them in the first frame and generates their motion with a separate optical-flow model, and other methods move them along trajectories supplied by the user~\cite{zheng2026versecrafter,zhang2026generative,vu2026unicamo}. DynaTokens~\cite{ma2026dynatokens} and WorldForge~V2~\cite{song2026worldforge} address object motion under camera control with tokens fitted to each scene or with guidance at inference. In contrast, we mask the moving objects during both training and inference, so that their motion comes from the model with no additional input, and we replace the external estimator with depth predicted by the video DiT itself, so no scale is fitted at inference.

\noindent\textbf{Geometry in Video Diffusion Models}
Video diffusion models learn 3D structure from videos alone: shallow probes on their frozen features recover depth~\cite{huang2512much}, and depth, Gaussians, poses or point tracks can be decoded from them~\cite{bahmani2026lyra,mahajan2026readit,lee2026mvtrack4gen}. A second line of work supervises this geometry to improve generation~\cite{jin2025posepilot}. Geometry Forcing~\cite{wu2026geometry} and ViCoDR~\cite{danier2025view} supervise the internal features with a 3D foundation model, JOG3R~\cite{huang2025jog3r} shows that fine-tuning with the video loss alone does not make the generated videos more 3D-consistent while an added 3D objective does, and FantasyWorld~\cite{dai2026fantasyworld}, GeoVideo~\cite{bai2026geovideo} and the concurrent UGG~\cite{kiruga2026ugg} predict video and geometry jointly.

Closest to our work, WVD~\cite{zhang2025world} trains a diffusion model to generate RGB frames and 3D coordinates together, and controls the camera by projecting the predicted points to the target views. CRePE~\cite{jin2026crepe} trains a geometry head through a camera adapter on a frozen video DiT and uses the predicted distance along each ray inside the positional encoding of the attention. Our approach differs in three ways. (i)~In these models above the geometry is an \emph{output} of the generator, whereas in ours it is the \emph{condition}: the depth of the input image is read before generation, in the units of the trajectory, and rendered into the input of the same frozen DiT, on videos with moving objects. WVD also renders from its own points, but trains the whole model on static scenes and never sees the camera. (ii)~CRePE describes its distance as a latent positional variable, not a metric depth estimate, and keeps it inside the attention; ours is an explicit depth map, scored against ground truth, that replaces the external estimator of rendering-based camera control. (iii)~We show that a depth head is more accurate on the adapters that steer the camera than on the frozen backbone, before these adapters receive any depth supervision (\cref{tab:ablation}).
\section{Method}
\label{sec:method}

Given a first frame $I_0$, a text prompt $c$ and a target camera trajectory $\{(\mathbf{K}, \mathbf{P}_t)\}_{t=0}^{T}$, where $\mathbf{P}_t = [\mathbf{R}_t \,|\, \mathbf{t}_t]$ is the world-to-camera transform of frame $t$ and $\mathbf{P}_0$ is the identity, our method generates a video that follows the trajectory while the objects in the scene keep their own motion (\cref{fig:teaser}). In this section, we show how \paper reads depth through the camera adapters with the \emph{Camera-Aware Depth Head} (CDH, \cref{sec:render}), trains the same adapters for camera and depth with the \emph{Depth Supervision Loss} (DSL, \cref{sec:depth}), and removes the moving objects from the render with \emph{Dynamic-Region Masking} (DRM, \cref{sec:contract}).

\subsection{Preliminaries}
\label{sec:prelim}

\noindent \textbf{Video DiT with an inpainting input}
We build on Wan2.1-Fun-InP~\cite{wan2025wan,aigc_apps_VideoX_Fun_2026}, an image-to-video diffusion transformer that denoises a latent video $\mathbf{z}$ conditioned on the text prompt, on a CLIP~\cite{radford2021learning} embedding of the first frame, and on an \emph{inpainting input} $\mathbf{y} = [\mathbf{m}; \mathcal{E}(\mathbf{m} \odot V)]$ concatenated to the noisy latent, where $V$ is a partially known video, $\mathbf{m}$ its mask of known pixels and $\mathcal{E}$ the video VAE. The model is trained by flow matching~\cite{lipman2022flow}: with $\mathbf{z}_\sigma = (1-\sigma)\mathbf{z} + \sigma\boldsymbol{\epsilon}$ and velocity target $\mathbf{v} = \boldsymbol{\epsilon} - \mathbf{z}$,
\begin{equation}
\mathcal{L}_{\text{FM}} = \mathbb{E}_{\sigma, \boldsymbol{\epsilon}} \left\| f_\theta(\mathbf{z}_\sigma, \sigma, c, \mathbf{y}) - \mathbf{v} \right\|^2 .
\label{eq:fm}
\end{equation}
We keep the backbone frozen.

\noindent \textbf{Camera-Aware Attention Adapters (CA3)}
Following S2MV~\cite{bourouis2026geometrically}, 
we add a parallel, zero-initialised attention adapter to a subset of the transformer blocks. Each adapter applies the projective positional encoding of~\cite{li2026cameras} to its queries, keys and values so that the attention between two tokens depends on the relative pose of their cameras. The adapters are the only trainable parameters of the generator (315M, about 2\% of the backbone).

\begin{figure}[t]
\centering
\input{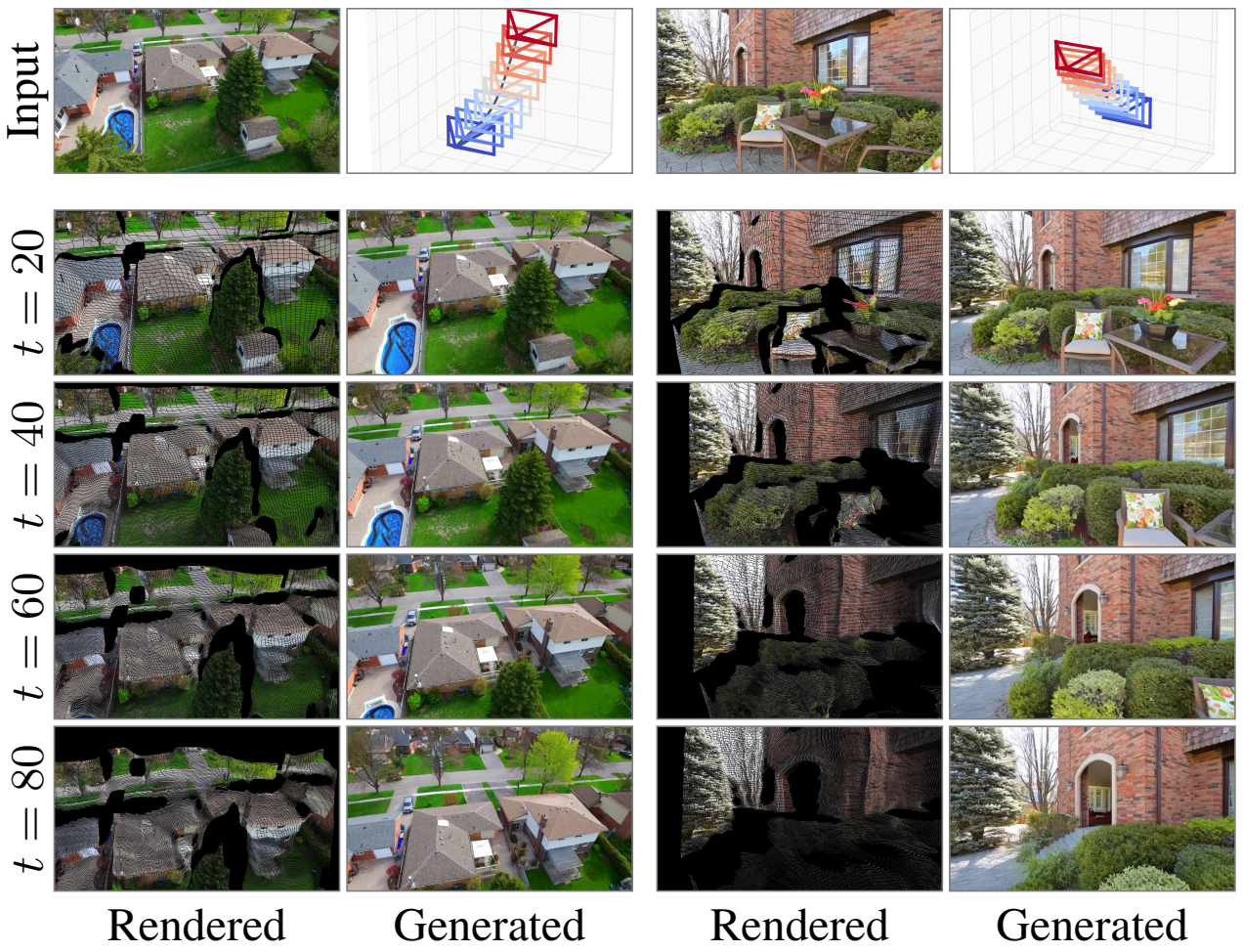}
\caption{
\emph{Rendered}: the input image, lifted to a point cloud with CDH (\cref{sec:render}) predicted depth and rendered from the camera of frame $t$ (\cref{eq:project}). 
\emph{Generated}: the generated frames conditioned on the rendered frames, the camera trajectory and the text prompt.
}
\label{fig:warp}
\vspace{-6mm}
\end{figure}

\subsection{Depth through the Camera Adapters}
\label{sec:render}

\begin{figure}[t!]
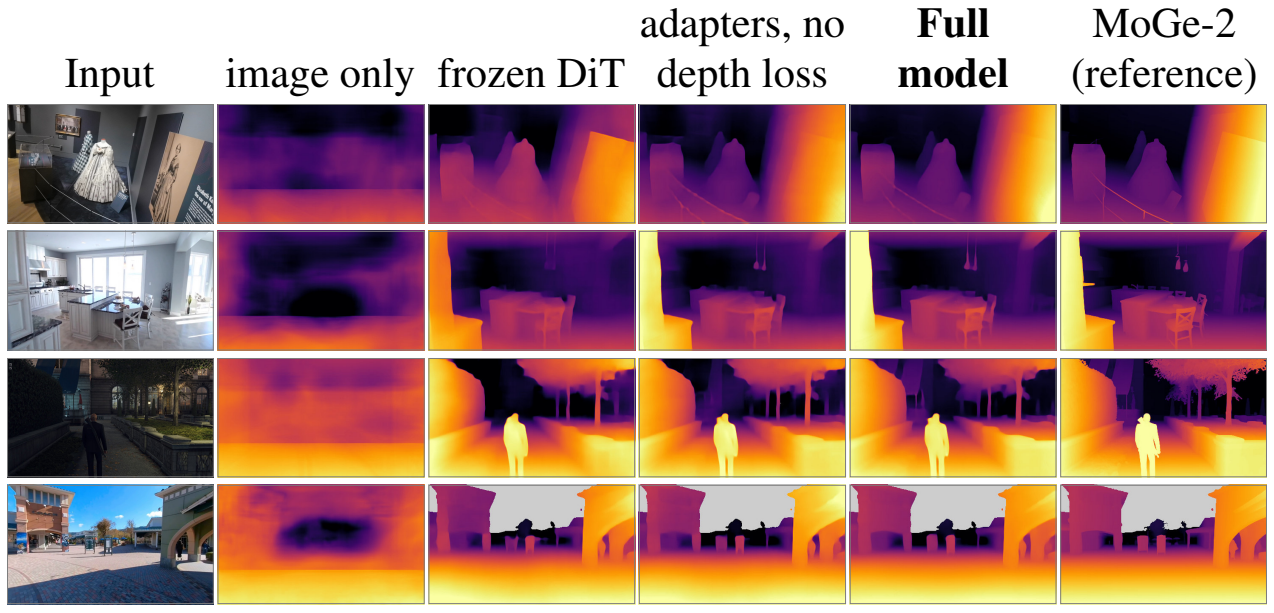

\centering
\begin{tikzpicture}
\node[anchor=south west,inner sep=0pt,outer sep=0.2pt,minimum width=0.5\linewidth] (img) at (0,0) {\phantom{\resizebox{\linewidth}{!}{\rule{196094951sp}{86305459sp}}}};
\begin{scope}[x={(img.south east)},y={(img.north west)}]
\input{fig/depth_D01_R107_O03_P05_tiles}
\input{fig/depth_D01_R107_O03_P05_labels_col}  
\end{scope}
\end{tikzpicture}
\caption{\textbf{Depth predicted by the CDH} on DL3DV, RealEstate10K, OmniWorld-Game and PanShot (top to bottom). The depth improves as the head reads the features of the DiT and then those of the camera adapters, and is closest to the reference with DSL. Near is bright. MoGe-2~\cite{wang2026moge} is shown as reference.}
\label{fig:depth}
\vspace{-6mm}
\end{figure}

The camera adapters give the DiT the capacity to follow a camera, but they leave it to learn from videos alone how every pixel of the scene moves under that camera. We instead provide this motion explicitly, by rendering the first frame along the target trajectory. Rendering needs a depth map, and our key observation is that the DiT can supply it: adapters that steer a camera have to relate the pixels of the scene across views, so they carry its geometry implicitly and we read it out as a depth map (\cref{tab:ablation,fig:depth}).

\noindent \textbf{Rendering the condition}
Let $D_0$ be a depth map of $I_0$ in the units of the camera trajectory. A pixel $\mathbf{u}$ of $I_0$ is lifted to the 3D point $\mathbf{X}(\mathbf{u}) = D_0(\mathbf{u}) \, \mathbf{K}^{-1} [\mathbf{u}; 1]$ and projected into frame $t$ at
\begin{equation}
\mathbf{u}_t = \pi\!\left(\mathbf{K} \, \mathbf{P}_t \, [\mathbf{X}(\mathbf{u}); 1]\right)
\label{eq:project}
\end{equation}
where $\pi$ is the perspective division. Rendering the resulting point cloud with a depth test yields a rendered frame $\hat{I}_t$ and a visibility mask $\mathbf{m}_t$, which is zero in the regions that the first frame does not show (\cref{fig:warp}). The rendered frames and their masks form the inpainting input of \cref{sec:prelim}, with $V = \{I_0, \hat{I}_1, \dots, \hat{I}_T\}$. The DiT then only has to fill in the unobserved regions and to generate the motion of the scene.

\noindent \textbf{Camera-Aware Depth Head (CDH)}
Rendering-based methods take $D_0$ from an external monocular estimator~\cite{wang2026moge,yang2024depth}. This depth is not expressed in the units of the camera trajectory, so a scale has to be estimated for every clip, and it adds a second model to the inference pipeline. We instead read $D_0$ through the camera adapters of the DiT itself, with a lightweight head, the CDH. One forward pass of the DiT at noise level $\sigma = 1$, with the first frame in the inpainting input and the camera adapters active under a static camera, gives the first-frame tokens $\mathbf{h}_0$ at an intermediate block. A small U-Net $g_\phi$ (9.6M parameters) takes $\mathbf{h}_0$ and $I_0$ and predicts the depth $D_0 = g_\phi(\mathbf{h}_0, I_0)$, together with a validity map that marks pixels without a usable depth, such as the sky. The head is camera-aware because $\mathbf{h}_0$ is computed with the camera adapters active; the same head on the frozen DiT is less accurate (\cref{tab:ablation}). 
The DiT thus renders its own condition: the depth comes from its features, and the rendered frames return to it through its inpainting input.

\begin{table*}[t]
\centering
\small
\setlength{\tabcolsep}{3pt}
\caption{\textbf{Quantitative comparison on four public benchmarks.} RotErr is in degrees. Travel is the motion of tracked image points~\cite{karaev2025cotracker3} relative to the real clip (1 is best). $^\dagger$ renders with the depth of an external estimator. Best in \textbf{bold}, second best \underline{underlined}.}
\vspace{-2mm}
\label{tab:camera}
\resizebox{\textwidth}{!}{%
\begin{tabular}{lcccccccccccc}
\toprule
 & \multicolumn{3}{c}{RealEstate10K} & \multicolumn{3}{c}{DL3DV} & \multicolumn{3}{c}{OmniWorld-Game} & \multicolumn{3}{c}{PanShot} \\
\cmidrule(lr){2-4}\cmidrule(lr){5-7}\cmidrule(lr){8-10}\cmidrule(lr){11-13}
\textbf{Method} & RotErr$\downarrow$ & TransErr$\downarrow$ & Travel & RotErr$\downarrow$ & TransErr$\downarrow$ & Travel & RotErr$\downarrow$ & TransErr$\downarrow$ & Travel & RotErr$\downarrow$ & TransErr$\downarrow$ & Travel \\
\midrule
\emph{Real clips} & 0.16 & 0.005 & 1 & 0.21 & 0.003 & 1 & 0.12 & 0.003 & 1 & 0.19 & 0.008 & 1 \\
\midrule
SCoPE-14B~\cite{yin2026scope} & 1.66 & 0.040 & 0.95 & 6.75 & 0.072 & 0.93 & 1.17 & 0.042 & 1.04 & 3.42 & 0.079 & 0.97 \\
LingBot-World~\cite{gao2026advancing} & 4.60 & 0.083 & 0.80 & 10.81 & 0.138 & 0.82 & 1.69 & 0.045 & 1.07 & 10.07 & 0.177 & 0.93 \\
Fun-14B Control-Camera~\cite{aigc_apps_VideoX_Fun_2026} & 1.80 & 0.063 & 0.85 & 10.59 & 0.139 & -- & 1.02 & 0.055 & 0.94 & 3.43 & 0.149 & 0.91 \\
\midrule
Uni3C$^\dagger$~\cite{cao2025uni3c} & 0.57 & 0.017 & 1.00 & \textbf{1.15} & \textbf{0.017} & 0.96 & 0.37 & \underline{0.015} & 1.07 & \underline{0.78} & 0.047 & 0.97 \\
Gen3C$^\dagger$~\cite{ren2025gen3c} & 0.99 & 0.024 & 1.08 & 1.89 & 0.033 & \underline{1.02} & \textbf{0.16} & \textbf{0.012} & 1.06 & 1.54 & 0.093 & 1.14 \\
\midrule
Ours$^\dagger$ & \textbf{0.41} & \textbf{0.016} & \textbf{1.00} & 1.65 & \underline{0.025} & \textbf{0.99} & \underline{0.33} & 0.019 & \underline{1.04} & \textbf{0.76} & \underline{0.047} & \underline{0.95} \\
Ours & \underline{0.50} & \underline{0.017} & \underline{0.99} & \underline{1.62} & 0.031 & \textbf{0.99} & 0.39 & 0.022 & \textbf{1.02} & 0.94 & \textbf{0.044} & \textbf{0.97} \\
\bottomrule
\end{tabular}}
\end{table*}
\begin{table*}[t]
\centering
\small
\setlength{\tabcolsep}{3pt}
\caption{\textbf{Visual quality.} PSNR, SSIM and LPIPS compare each generated frame with the real frame of the same time step on the two static benchmarks.
FID and FVD are computed against the real clips. $^\dagger$ renders with the depth of an external estimator. }
\vspace{-2mm}
\label{tab:quality}
\resizebox{\textwidth}{!}{%
\begin{tabular}{lcccccccccccccc}
\toprule
 & \multicolumn{5}{c}{RealEstate10K} & \multicolumn{5}{c}{DL3DV} & \multicolumn{2}{c}{OmniWorld-Game} & \multicolumn{2}{c}{PanShot} \\
\cmidrule(lr){2-6}\cmidrule(lr){7-11}\cmidrule(lr){12-13}\cmidrule(lr){14-15}
\textbf{Method} & PSNR$\uparrow$ & SSIM$\uparrow$ & LPIPS$\downarrow$ & FID$\downarrow$ & FVD$\downarrow$ & PSNR$\uparrow$ & SSIM$\uparrow$ & LPIPS$\downarrow$ & FID$\downarrow$ & FVD$\downarrow$ & FID$\downarrow$ & FVD$\downarrow$ & FID$\downarrow$ & FVD$\downarrow$ \\
\midrule
SCoPE-14B~\cite{yin2026scope} & 14.22 & 0.474 & 0.434 & 12.36 & 104.4 & 12.08 & 0.306 & 0.548 & 22.87 & 287.2 & 26.52 & 345.1 & \textbf{45.37} & \textbf{432.8} \\
LingBot-World~\cite{gao2026advancing} & 13.23 & 0.435 & 0.517 & 14.09 & 135.1 & 11.86 & 0.298 & 0.563 & 24.59 & 270.8 & 24.24 & \textbf{223.9} & 56.29 & 556.2 \\
Fun-14B Control-Camera~\cite{aigc_apps_VideoX_Fun_2026} & 13.32 & 0.445 & 0.520 & 14.73 & 161.9 & 11.42 & 0.281 & 0.599 & 36.07 & 506.2 & 28.19 & 406.3 & 48.44 & 495.0 \\
\midrule
Uni3C$^\dagger$~\cite{cao2025uni3c} & 14.43 & 0.488 & 0.440 & 13.70 & 101.8 & 13.24 & 0.358 & 0.498 & 24.04 & \underline{177.8} & 28.95 & 261.6 & 48.58 & 496.9 \\
Gen3C$^\dagger$~\cite{ren2025gen3c} & 14.15 & 0.477 & 0.469 & 13.69 & 106.8 & 13.24 & \underline{0.363} & 0.525 & 25.50 & 202.5 & 45.04 & 574.4 & 49.46 & 518.0 \\
\midrule
Ours$^\dagger$ & \underline{14.71} & \underline{0.492} & \underline{0.430} & \underline{12.00} & \underline{98.7} & \underline{13.40} & 0.358 & \underline{0.486} & \underline{22.74} & 191.6 & \underline{24.03} & 247.6 & \underline{45.91} & 496.8 \\
Ours & \textbf{16.00} & \textbf{0.544} & \textbf{0.352} & \textbf{11.01} & \textbf{84.4} & \textbf{13.78} & \textbf{0.371} & \textbf{0.463} & \textbf{21.38} & \textbf{177.2} & \textbf{23.24} & \underline{233.6} & 46.00 & \underline{472.7} \\
\bottomrule
\end{tabular}}
\vspace{-3mm}
\end{table*}


\subsection{Scale from the Training Cameras}
\label{sec:depth}

The CDH reads features that were never supervised with depth. We therefore supervise depth through the camera adapters themselves, so that a single set of adapters learns camera control and depth (\cref{tab:ablation}).

\noindent \textbf{Depth Supervision Loss (DSL)}
The training videos come with known cameras, which fix the scale of the depth. For a target frame $I_t$ of the same clip, the predicted depth reconstructs the first frame from $I_t$ by \cref{eq:project},
\begin{equation}
\tilde{I}_{0}^{(t)}(\mathbf{u}) = I_t\!\left(\pi\!\left(\mathbf{K} \mathbf{P}_t [D_0(\mathbf{u}) \mathbf{K}^{-1}[\mathbf{u};1]; 1]\right)\right),
\label{eq:reproj}
\end{equation}
we minimise the photometric error on the static pixels $\Omega$,
\begin{equation}
\mathcal{L}_{\text{photo}} = \frac{1}{|\Omega|}\sum_{\mathbf{u} \in \Omega} \min_{t \in \mathcal{T}} \rho\!\left(\tilde{I}_0^{(t)}(\mathbf{u}), I_0(\mathbf{u})\right),
\label{eq:depthloss}
\end{equation}
where $\rho$ combines SSIM and $L_1$~\cite{godard2019digging}, the minimum over several target frames $\mathcal{T}$ handles occlusion, and $\Omega$ excludes the moving objects (\cref{sec:contract}). Since the cameras enter \cref{eq:reproj} with their translations, only a depth in the units of the camera trajectory explains the motion of the pixels. The photometric error alone is weak in textureless regions, so we add a shape term $\mathcal{L}_{\text{shape}}$ that compares the predicted log-depth with that of a monocular teacher~\cite{wang2026moge} after removing the teacher's scale, and a validity term $\mathcal{L}_{\text{valid}}$ on the validity map. The depth loss is $\mathcal{L}_{\text{depth}} = \mathcal{L}_{\text{photo}} + \mathcal{L}_{\text{shape}} + \mathcal{L}_{\text{valid}}$. The scale thus comes from the camera motion (\cref{tab:scale}) and the shape from the teacher, which is used only during training.

\noindent \textbf{One set of adapters for camera and depth}
\label{sec:train}
The CDH reads its tokens with the camera adapters active, so the gradient of the depth loss reaches the adapters. Each training step updates the adapters on a video clip and on a first frame with the total objective
\begin{equation}
\mathcal{L}_{\text{total}} = \mathcal{L}_{\text{FM}} + \lambda_{\text{depth}} \, \mathcal{L}_{\text{depth}} ,
\label{eq:total}
\end{equation}
where $\lambda_{\text{depth}}$ balances the gradients of the two terms on the adapters, and the CDH is trained with $\mathcal{L}_{\text{depth}}$. Training follows a curriculum: the adapters are first trained with $\mathcal{L}_{\text{FM}}$ alone, then the CDH is introduced with $\mathcal{L}_{\text{depth}}$, and finally both terms are optimised together. During training the rendered frames are built with the teacher's depth scaled to the cameras of each clip, so the teacher again supplies only the shape; at inference they are built with the predicted depth.

\subsection{Dynamic-Region Masking (DRM)}
\label{sec:contract}

A rendered first frame contains every pixel of the image, including the people. An inpainting model copies the pixels it is given, so a moving object that is rendered with the static scene stays frozen in the generated video, and with longer training it is replaced by a different object.

We therefore remove the moving objects from the rendered frames. We detect the pixels that may move in the first frame, $\mathbf{s}_0$, with an off-the-shelf segmenter restricted to people, vehicles and animals~\cite{cheng2022masked}, and mark them as unknown in every rendered frame,
\begin{equation}
\mathbf{m}_t \leftarrow \mathbf{m}_t \wedge \neg \, \mathbf{s}_0 \wedge \neg \, \mathrm{splat}(\mathbf{s}_0)_t , \qquad \hat{I}_t \leftarrow \mathbf{m}_t \odot \hat{I}_t ,
\label{eq:cut}
\end{equation}
which covers both the place the objects occupy in the first frame and the pixels they would cover under the target camera. The rendered frames now control the camera through the static scene only, and the DiT generates the motion of the objects, with no object-motion input from the user (\cref{tab:still}). Under a static camera ($\mathbf{P}_t = \mathbf{P}_0$) every rendered frame is the first frame without its moving objects.

We apply the masking during training as well as at inference. This is the step that matters: a model that has only seen complete rendered frames treats a hole as a region to inpaint with anything plausible, whereas a model trained with the masking learns that the hole is where the object of the first frame continues to move.

\noindent \textbf{Inference}
One forward pass of the DiT on $I_0$ gives $\mathbf{h}_0$ and the depth $D_0$, the segmenter gives $\mathbf{s}_0$, and the target cameras give the rendered frames of \cref{eq:project,eq:cut}. Inference requires no external depth estimator and no scale estimation.
\vspace{-6mm}
\section{Experiments}
\label{sec:exp}

\begin{figure*}[t!]
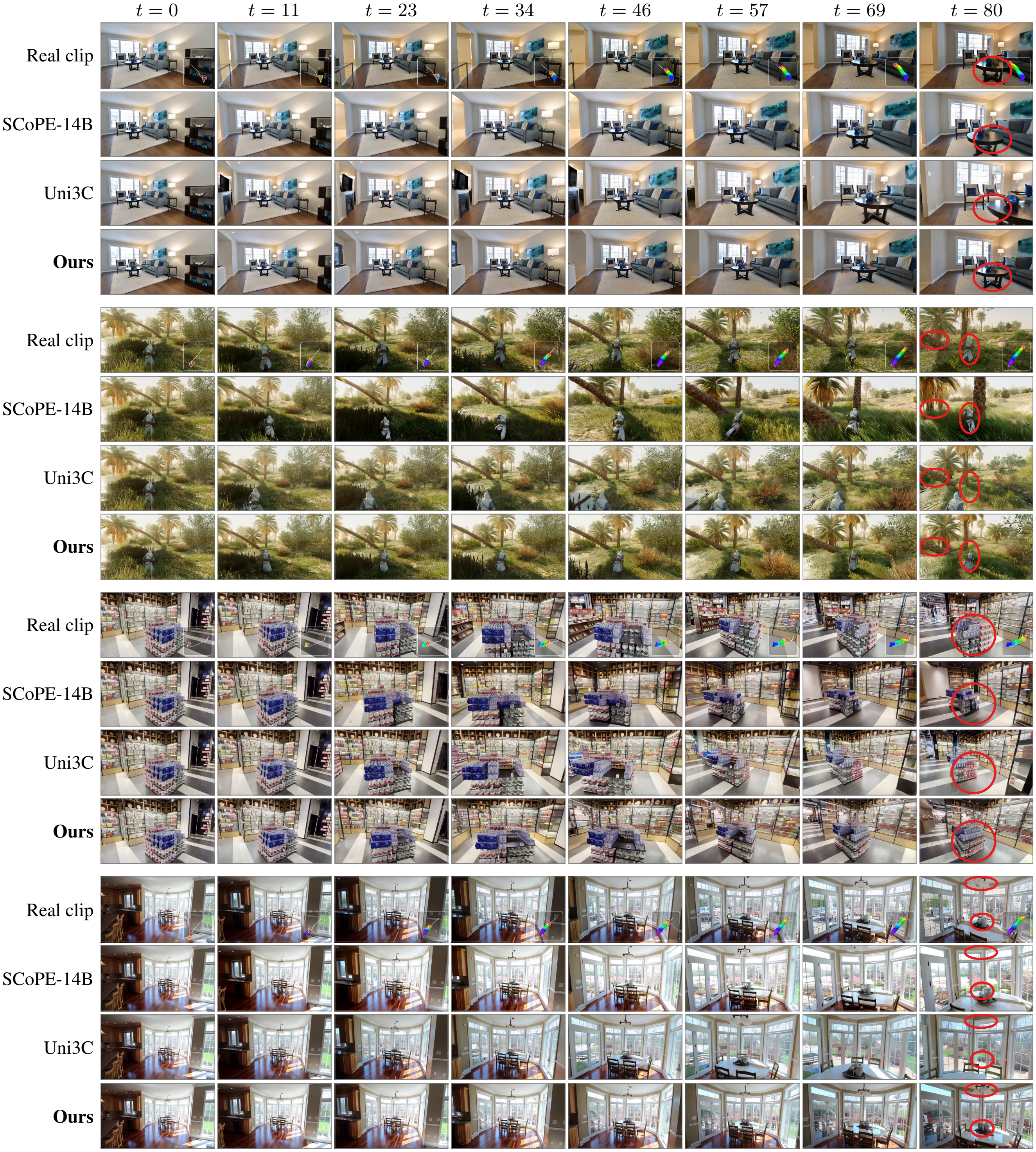

\centering
\begin{tikzpicture}
\node[anchor=south west,inner sep=0pt,outer sep=0.2pt,minimum width=\linewidth] (img) at (0,0) {\phantom{\resizebox{\linewidth}{!}{\rule{196094951sp}{218000224sp}}}};
\begin{scope}[x={(img.south east)},y={(img.north west)}]
\input{fig/results_v4_8f_R15_O05_D12_R03_tiles}
\input{fig/results_v4_8f_R15_O05_D12_R03_labels}
\end{scope}
\end{tikzpicture}
\vspace{-7mm}
\caption{\textbf{Qualitative comparison} on RE10K, OmniWorld-Game, DL3DV. 
Every model receives the first frame of the real clip and its camera path.
Red circles mark the same places in all four rows of the last frame, around objects of the real clip: the coffee table, the leaning palm tree and the character, the stand of water bottles, the ceiling lamp and the centrepiece of the table. \paper keeps them in place. 
\vspace{-5mm}
}
\label{fig:qualitative}
\end{figure*}

\subsection{Experimental Setup}
\label{sec:setup}

\noindent \textbf{Datasets and metrics}
Following SCoPE~\cite{yin2026scope}, we train on RealEstate10K~\cite{zhou2018stereo}, DL3DV~\cite{ling2024dl3dv}, OmniWorld~\cite{zhou2025omniworld} and PanShot~\cite{zhang2026unified}. We evaluate on four public test sets (200, 140, 168 and 69 clips): RealEstate10K and DL3DV contain static scenes, while OmniWorld-Game and PanShot contain moving objects. Each model receives the first frame, the caption and the camera trajectory of the real clip. As in SCoPE, the translations of every trajectory are expressed relative to the near depth of the scene, so all clips share one unit. We estimate the cameras of the generated videos with ViPE~\cite{huang2025vipe} and report the rotation error (\textbf{RotErr}$\downarrow$) and the translation error (\textbf{TransErr}$\downarrow$) against the target trajectory. Visual quality is measured with \textbf{FID}$\downarrow$~\cite{heusel2017gans} and \textbf{FVD}$\downarrow$~\cite{unterthiner2018towards} against the real clips and, on the two static benchmarks, with \textbf{PSNR}$\uparrow$, \textbf{SSIM}$\uparrow$ and \textbf{LPIPS}$\downarrow$ of each generated frame against the real frame of the same time step.

\noindent \textbf{Baselines}
We compare against the trajectory-conditioned models SCoPE-14B~\cite{yin2026scope}, LingBot-World~\cite{gao2026advancing} and Wan2.1-Fun-14B Control-Camera~\cite{aigc_apps_VideoX_Fun_2026}, and against the rendering-based models Uni3C~\cite{cao2025uni3c} and Gen3C~\cite{ren2025gen3c}, which rely on an external depth estimator. All baselines are run from their public releases on the same clips.

\noindent \textbf{Implementation details}
We build on the frozen Wan2.1-Fun-14B-InP~\cite{aigc_apps_VideoX_Fun_2026} and train only the CA3 adapters and the CDH. 81 frames at $480\times832$. \paper adds less than 3\% the time to generate one video compared to \cite{aigc_apps_VideoX_Fun_2026}.

\subsection{Comparison with Baselines}
\label{sec:camera}

\noindent \textbf{Trajectory-conditioned models}
In \cref{tab:camera}, \paper outperforms all of them on every benchmark in both rotation and translation error, reducing the rotation error of SCoPE-14B by more than 65\% everywhere. The amount of image motion also matches the real clip: median Travel within 3\% of 1 on every benchmark, check \cref{fig:qualitative} last column.

\noindent \textbf{Rendering-based models}
This comparison is the test of our claim since these models are given the depth of an external estimator and a scale for every clip (estimated from its first frame),
and \paper is given neither. With the depth of the DiT itself, \paper is more accurate in rotation than Uni3C on RE10K, and on par with it on OmniWorld-Game and PanShot. Its camera also travels closer to the distance of the real clip than both rendering-based baselines. \paper attains the lowest FID of all methods on three of the four benchmarks. PanShot has only 69 clips, which makes its FID and FVD noisy. \paper is also within \SI{0.2}{\degree} of the same model rendered with an external estimator (Ours$^\dagger$) on every benchmark, with better visual quality and better camera travel. With the same generator, rendering with the DiT's own depth instead of an external estimator brings the frames closer to the real clip ($+1.3$\,dB on RE10K, $+0.4$\,dB on DL3DV in \cref{tab:quality}). Gen3C attains the lowest errors on OmniWorld-Game (\cref{tab:camera}), but it freezes the moving objects (\cref{sec:decoupling}). 

\noindent \textbf{Where rendering one frame ends} On 78\% test clips whose camera turns by less than \SI{60}{\degree}, \paper is on par or better than Uni3C. The difference concentrates on turns above \SI{120}{\degree}, almost all in DL3DV, where the first frame has left the view and the rendered frames are empty. Both \paper and Gen3C lose accuracy there. Uni3C loses less because in addition to the rendered frames it also conditions on Plücker rays that are added for large turns (Sec 4.1 in ~\cite{cao2025uni3c}). 

\subsection{3D Consistency}
\label{sec:consistency}
\begin{table}[t]
\centering
\small
\setlength{\tabcolsep}{3.5pt}
\caption{\textbf{3D consistency} on RE10K and DL3DV. Epi is in pixels, TSED (threshold of 2 pixels) in percent. $^\dagger$ renders with the depth of an external estimator.}
\vspace{-3.4mm}
\label{tab:consistency}
\begin{tabular}{lcc}
\toprule
\textbf{Method} & Epi$\downarrow$ & TSED$\uparrow$ \\
\midrule
\emph{Real clips} & 0.45 & 84.2 \\
\midrule
SCoPE-14B~\cite{yin2026scope} & 7.86 & 5.8 \\
LingBot-World~\cite{gao2026advancing} & 13.32 & 3.0 \\
Fun-14B Control-Camera~\cite{aigc_apps_VideoX_Fun_2026} & 7.73 & 11.5 \\
\midrule
Uni3C$^\dagger$~\cite{cao2025uni3c} & 1.21 & 55.4 \\
Gen3C$^\dagger$~\cite{ren2025gen3c} & 2.68 & 39.0 \\
\midrule
Ours$^\dagger$ & \textbf{0.94} & \textbf{58.0} \\
Ours & \underline{1.07} & \underline{57.5} \\
\bottomrule
\end{tabular}
\vspace{-5mm}

\end{table}

We evaluate the 3D consistency of the generated videos on the two static benchmarks, RE10K and DL3DV (\cref{tab:consistency}). We report the epipolar error of SIFT~\cite{lowe2004distinctive} matches between the first frame and later frames under the target cameras (\textbf{Epi}$\downarrow$), which requires the video to show a single rigid scene seen from the requested viewpoints. We also report \textbf{TSED}$\uparrow$~\cite{yu2023long}, the percentage of neighbouring frame pairs that are consistent with the target cameras. \paper attains a lower Epi and a higher TSED than every baseline.

\subsection{Do the Camera Adapters Encode Depth?}
\label{sec:ablations}

\cref{tab:ablation} tests if (i) camera control and depth can share one representation, and (ii) the DiT's own depth is enough to control the camera with no scale estimated at inference.
\begin{table}[t]
\centering
\small
\caption{\textbf{Depth and ablation study} on the four benchmarks of \cref{tab:camera}. Row (d) is the full model; rows (b), (c), (e), (f) share one generator. \emph{AbsRel}: error of the predicted depth after scale alignment, against the teacher's depth and against ground-truth depth (OmniWorld-Game). \emph{Epi}: epipolar error of the generated videos under the target cameras (in pixels) on the two static benchmarks.}
\vspace{-3mm}
\label{tab:ablation}
\setlength{\tabcolsep}{2.6pt}
\begin{tabular}{clcccc}
\toprule
 & & \multicolumn{2}{c}{AbsRel$\downarrow$} & & \\
\cmidrule(lr){3-4}
 & \textbf{Configuration} & Teacher & GT & RotErr$\downarrow$ & Epi$\downarrow$ \\
\midrule
(a) & head on the image only & 0.378 & 0.376 & 1.87 & 2.24 \\
(b) & head on the frozen DiT & 0.120 & 0.153 & 0.64 & 1.13 \\
(c) & adapters, no depth loss & 0.102 & 0.136 & 0.57 & 1.07 \\
(d) & Full model & \textbf{0.072} & \textbf{0.107} & 0.56 & \textbf{1.07} \\
\midrule
(e) & separate adapters for depth & 0.079 & 0.117 & \textbf{0.54} & 1.10 \\
(f) & external depth~\cite{wang2026moge} & -- & \emph{0.097} & \emph{0.51} & \emph{1.00} \\
\bottomrule
\end{tabular}
\vspace{-3mm}
\end{table}

\begin{table}[t]
\centering
\small
\setlength{\tabcolsep}{3pt}
\caption{\textbf{Scale of the rendered depth} Depth over the depth at the scale that fits the cameras of each clip (538 test clips) and over ground-truth depth (OmniWorld-Game, 168 clips): median, middle half, and share of clips within 10\% (W10, in \%). Closer to 1 is better. MoGe-2~\cite{wang2026moge} is scaled by (1) its own near depth, and (2) by our first-frame rule as in Ours$^\dagger$.}
\vspace{-3mm}
\label{tab:scale}
\begin{tabular}{lccccc}
\toprule
 & \multicolumn{3}{c}{Camera fit} & \multicolumn{2}{c}{Ground truth} \\
\cmidrule(lr){2-4}\cmidrule(lr){5-6}
\textbf{Depth} & Med. & Mid.\ half & W10$\uparrow$ & Med. & W10$\uparrow$ \\
\midrule
MoGe-2 / near depth & 1.16 & 0.99--1.51 & 28 & 1.40 & 16 \\
MoGe-2, our rule$^\dagger$ & 1.03 & 0.81--1.48 & 16 & 1.18 & 21 \\
Ours (CDH) & \textbf{1.01} & 0.88--1.17 & \textbf{37} & \textbf{1.04} & \textbf{33} \\
\bottomrule
\end{tabular}
\vspace{-5mm}
\end{table}

\begin{itemize}
\item \textbf{Camera control gives depth} (a,\,b,\,c).
A head on the image alone fails. On the features of the frozen backbone, a plain depth branch on a video model, it reaches 0.120, and on those of the camera adapters, which were not trained for depth, 0.102. The adapters learn geometry from the camera task alone.

\item \textbf{Depth gives camera control} (b,\,c,\,f).
With the generator fixed, reading depth from the camera adapters instead of the frozen backbone lowers the rotation error from 0.64 to 0.57 and the epipolar error from 1.13 to 1.07. The teacher's own depth gives 0.51 and 1.00.

\item \textbf{One representation} (c,\,d,\,e).
Supervising the adapters with DSL lowers the depth error from 0.102 to 0.072 at nearly the same rotation and epipolar error. A separate set of adapters for depth has higher depth error and a rotation error within \SI{0.02}{\degree} of (d), so a single set learns both tasks.

\item \textbf{Scale without estimation} (d,\,f).
With no scale estimated at inference, the predicted depth is closer to the scale that fits the cameras of each clip, and to ground-truth depth, than the external estimator under either scale rule (\cref{tab:scale}); against the near-depth rule the two are level on DL3DV and PanShot. The scale decides how far the camera travels: rendering the same clip with a depth 1.5 times too deep shortens the camera path to 0.71 of its length. With the DiT's own depth, which is in the units of the trajectory, the frames are closer to the real clip on every measure of both static benchmarks ($+1.3$\,dB on RE10K, \cref{tab:quality}) and the camera ends closer to the real distance, without a second model. An external estimator is only slightly more accurate in rotation.
\end{itemize}

\subsection{Decoupling Camera and Object Motion}
\label{sec:decoupling}

To test whether camera motion is decoupled from object motion, we give each model a static camera on clips of the two dynamic benchmarks (\cref{tab:still}). A decoupled model keeps the background still while the objects keep moving. The trajectory-conditioned SCoPE-14B and LingBot-World rarely hold the camera, the camera of Uni3C follows the moving objects, and Gen3C holds the camera but freezes the objects. Fun-14B Control-Camera holds the camera in most clips, but is far less accurate when the camera moves (\cref{tab:camera}). \paper holds the camera in every clip while the objects keep moving. The same model without the masking at inference freezes the objects, confirming that DRM is what decouples the two motions.

\begin{table}[t]
\centering
\small
\setlength{\tabcolsep}{3.5pt}
\caption{\textbf{Static-camera test.} Each model is asked for a static camera on OmniWorld-Game and PanShot benchmarks clips of \cref{tab:camera}. \emph{Background}: motion of the background in pixels per frame. \emph{Hold}: share of clips (\%) whose background moves less than 0.1 pixels per frame. \emph{Motion}: motion of the objects relative to the real clip. Hold and Motion are measured on the 80 clips whose objects move in the real video. \emph{Ours w/o DRM}: the same model without the masking at inference.}
\vspace{-2mm}
\label{tab:still}
\begin{tabular}{lccc}
\toprule
\textbf{Method} & Background$\downarrow$ & Hold$\uparrow$ & Motion$\uparrow$ \\
\midrule
SCoPE-14B~\cite{yin2026scope} & 1.20 & 21 & 0.65 \\
LingBot-World~\cite{gao2026advancing} & 2.70 & 14 & 0.96 \\
Fun-14B Control-Camera~\cite{aigc_apps_VideoX_Fun_2026} & 0.017 & 90 & 0.69 \\
Uni3C~\cite{cao2025uni3c} & 0.039 & 59 & 0.77 \\
Gen3C~\cite{ren2025gen3c} & 0.003 & 100 & 0.00 \\
\midrule
Ours w/o DRM & 0.007 & 100 & 0.01 \\
Ours & 0.008 & 100 & 0.71 \\
\bottomrule
\end{tabular}
\vspace{-5mm}
\end{table}

\subsection{Limitations and Future Work}
\label{sec:limitations}
DRM relies on a first-frame segmenter, so a moving object that it misses stays frozen. Under a static camera, the generated objects move less (0.71 \cref{tab:still}) than in the real clips. When the input image itself implies a moving camera, such as a view from a vehicle or a cyclist with a headcam, the model can follow the image instead of the static request (supplementary material). Once the camera has turned past the first frame, the rendered frames are empty. Rendering onward from the generated frames is left to future work.
\vspace{-2mm}  
\section{Conclusion}
\label{sec:conclusion}

We presented \paper, in which a video DiT predicts the depth that controls its own camera, with the moving objects masked out of the rendered frames.
The model matches the rotation accuracy of the most accurate rendering-based model on three of four benchmarks without an external depth estimator and scale fitting. Camera control and depth improve each other: adapters trained only to follow the camera already encode depth, rendering with that depth makes the camera more accurate, and a single set of adapters learns both.
Our results show that the geometry required for camera control is within the video model itself, which we believe opens a direction towards video models that generate and reconstruct dynamic scenes together.   
{
    \small
    \bibliographystyle{ieeenat_fullname}
    \bibliography{new_main}

@String(CVPR= {IEEE Conf. Comput. Vis. Pattern Recog.})

@String(ICCV= {Int. Conf. Comput. Vis.})

@String(ECCV= {Eur. Conf. Comput. Vis.})

@String(TOG= {ACM Trans. Graph.})

@String(ICLR = {Int. Conf. Learn. Represent.})

@String(CVPR  = {CVPR})

@String(ICCV  = {ICCV})

@String(ECCV  = {ECCV})

@String(TOG   = {ACM TOG})

@String(ICLR  = {ICLR})

@inproceedings{he2025cameractrl,
  title={Cameractrl: Enabling camera control for video diffusion models},
  author={He, Hao and Xu, Yinghao and Guo, Yuwei and Wetzstein, Gordon and Dai, Bo and Li, Hongsheng and Yang, Ceyuan},
  booktitle={International Conference on Learning Representations},
  volume={2025},
  pages={100433--100464},
  year={2025}
}

@inproceedings{wang2024motionctrl,
  title={Motionctrl: A unified and flexible motion controller for video generation},
  author={Wang, Zhouxia and Yuan, Ziyang and Wang, Xintao and Li, Yaowei and Chen, Tianshui and Xia, Menghan and Luo, Ping and Shan, Ying},
  booktitle={ACM SIGGRAPH 2024 Conference Papers},
  pages={1--11},
  year={2024}
}

@article{yin2026scope,
  title={SCoPE: Sightline-coordinate positional encoding for video diffusion transformers},
  author={Yin, Minghao and Lu, Jiahao and Hu, Wenbo and Zhao, Wang and Shan, Ying and Han, Kai},
  journal={arXiv preprint arXiv:2606.27345},
  year={2026}
}

@inproceedings{bahmani2025ac3d,
  title={Ac3d: Analyzing and improving 3d camera control in video diffusion transformers},
  author={Bahmani, Sherwin and Skorokhodov, Ivan and Qian, Guocheng and Siarohin, Aliaksandr and Menapace, Willi and Tagliasacchi, Andrea and Lindell, David B and Tulyakov, Sergey},
  booktitle={2025 IEEE/CVF Conference on Computer Vision and Pattern Recognition (CVPR)},
  pages={22875--22889},
  year={2025},
  organization={IEEE}
}

@inproceedings{he2025cameractrl2,
  title={Cameractrl ii: Dynamic scene exploration via camera-controlled video diffusion models},
  author={He, Hao and Yang, Ceyuan and Lin, Shanchuan and Xu, Yinghao and Wei, Meng and Gui, Liangke and Zhao, Qi and Wetzstein, Gordon and Jiang, Lu and Li, Hongsheng},
  booktitle={2025 IEEE/CVF International Conference on Computer Vision (ICCV)},
  pages={13416--13426},
  year={2025},
  organization={IEEE}
}

@article{li2026cameras,
  title={Cameras as relative positional encoding},
  author={Li, Ruilong and Yi, Brent and Liu, Junchen and Gao, Hang and Ma, Yi and Kanazawa, Angjoo},
  journal={Advances in Neural Information Processing Systems},
  volume={38},
  pages={15984--16009},
  year={2026}
}

@inproceedings{zhang2026unified,
  title={Unified camera positional encoding for controlled video generation},
  author={Zhang, Cheng and Li, Boying and Wei, Meng and Cao, Yan-Pei and Gambardella, Camilo and Phung, Dinh and Cai, Jianfei},
  booktitle={Proceedings of the IEEE/CVF Conference on Computer Vision and Pattern Recognition},
  pages={38027--38037},
  year={2026}
}

@inproceedings{bourouis2026geometrically,
  title={Geometrically Consistent Multi-view Scene Generation from Freehand Sketches},
  author={Bourouis, Ahmed and Ozkan, Savas and Maracani, Andrea and Song, Yi-Zhe and Ozay, Mete},
  booktitle={European Conference on Computer Vision},
  pages={21--39},
  year={2026},
  organization={Springer}
}

@article{yu2024viewcrafter,
  title={Viewcrafter: Taming video diffusion models for high-fidelity novel view synthesis},
  author={Yu, Wangbo and Xing, Jinbo and Yuan, Li and Hu, Wenbo and Li, Xiaoyu and Huang, Zhipeng and Gao, Xiangjun and Wong, Tien-Tsin and Shan, Ying and Tian, Yonghong},
  journal={arXiv preprint arXiv:2409.02048},
  year={2024}
}

@inproceedings{ren2025gen3c,
  title={Gen3c: 3d-informed world-consistent video generation with precise camera control},
  author={Ren, Xuanchi and Shen, Tianchang and Huang, Jiahui and Ling, Huan and Lu, Yifan and Nimier-David, Merlin and M{\"u}ller, Thomas and Keller, Alexander and Fidler, Sanja and Gao, Jun},
  booktitle={2025 IEEE/CVF Conference on Computer Vision and Pattern Recognition (CVPR)},
  pages={6121--6132},
  year={2025},
  organization={IEEE}
}

@inproceedings{wang2026epic,
  title={Epic: Efficient video camera control learning with precise anchor-video guidance},
  author={Wang, Zun and Cho, Jaemin and Li, Jialu and Lin, Han and Yoon, Jaehong and Zhang, Yue and Bansal, Mohit},
  booktitle={Forty-third International Conference on Machine Learning},
  year={2026}
}

@inproceedings{cao2025uni3c,
  title={Uni3c: Unifying precisely 3d-enhanced camera and human motion controls for video generation},
  author={Cao, Chenjie and Zhou, Jingkai and Li, Shikai and Liang, Jingyun and Yu, Chaohui and Wang, Fan and Xue, Xiangyang and Fu, Yanwei},
  booktitle={Proceedings of the SIGGRAPH Asia 2025 Conference Papers},
  pages={1--12},
  year={2025}
}

@article{chen2026hierarchical,
  title={Hierarchical Diffusion for Camera-controlled Autoregressive Video Generation},
  author={Chen, Kaihua and Gong, Yiming and Ramanan, Deva and Khurana, Tarasha},
  journal={arXiv preprint arXiv:2610.37983},
  year={2026}
}

@article{huang2025voyager,
  title={Voyager: Long-range and world-consistent video diffusion for explorable 3d scene generation},
  author={Huang, Tianyu and Zheng, Wangguandong and Wang, Tengfei and Liu, Yuhao and Wang, Zhenwei and Wu, Junta and Jiang, Jie and Li, Hui and Lau, Rynson and Zuo, Wangmeng and others},
  journal={ACM Transactions on Graphics (TOG)},
  volume={44},
  number={6},
  pages={1--15},
  year={2025},
  publisher={ACM, New York, NY, USA}
}

@inproceedings{chen2026beyond,
  title={Beyond Inpainting: Unleash 3D Understanding for Stable Camera-Controlled Video Re-Rendering},
  author={Chen, Dong-Yu and Guo, Yixin and Yang, Shuojin and Mu, Tai-Jiang and Hu, Shi-Min},
  booktitle={European Conference on Computer Vision},
  pages={148--166},
  year={2026},
  organization={Springer}
}

@inproceedings{jin2025flovd,
  title={Flovd: Optical flow meets video diffusion model for enhanced camera-controlled video synthesis},
  author={Jin, Wonjoon and Dai, Qi and Luo, Chong and Baek, Seung-Hwan and Cho, Sunghyun},
  booktitle={2025 IEEE/CVF Conference on Computer Vision and Pattern Recognition (CVPR)},
  pages={2040--2049},
  year={2025},
  organization={IEEE}
}

@article{bai2026geovideo,
  title={Geovideo: Introducing geometric regularization into video generation model},
  author={Bai, Yunpeng and Fang, Shaoheng and Yu, Chaohui and Wang, Fan and Huang, Qixing},
  journal={Advances in Neural Information Processing Systems},
  volume={38},
  pages={57602--57622},
  year={2026}
}

@inproceedings{bahmani2026lyra,
  title={Lyra: Generative 3d scene reconstruction via video diffusion model self-distillation},
  author={Bahmani, Sherwin and Shen, Tianchang and Ren, Jiawei and Huang, Jiahui and Jiang, Yifeng and Turki, Haithem and Tagliasacchi, Andrea and Lindell, David and Gojcic, Zan and Fidler, Sanja and others},
  booktitle={International Conference on Learning Representations},
  volume={2026},
  pages={82850--82880},
  year={2026}
}

@article{mahajan2026readit,
  title={ReaDiT Guidance: Control for Image and Video Generation using Diffusion Transformer Features},
  author={Mahajan, Jay and Liu, Chang and Makharov, Rauf and Shah, Viraj and Schwing, Alexander and Lazebnik, Svetlana},
  journal={arXiv preprint arXiv:2609.04649},
  year={2026}
}

@inproceedings{jin2025posepilot,
  title={PosePilot: Steering camera pose for generative world models with self-supervised depth},
  author={Jin, Bu and Li, Weize and Yang, Baihan and Zhu, Zhenxin and Jiang, Junpeng and Gao, Huan-ang and Sun, Haiyang and Zhan, Kun and Hu, Hengtong and Zhang, Xueyang and others},
  booktitle={2025 IEEE/RSJ International Conference on Intelligent Robots and Systems (IROS)},
  pages={8051--8058},
  year={2025},
  organization={IEEE}
}

@article{wan2025wan,
  title={Wan: Open and advanced large-scale video generative models},
  author={Wan, Team and Wang, Ang and Ai, Baole and Wen, Bin and Mao, Chaojie and Xie, Chen-Wei and Chen, Di and Yu, Feiwu and Zhao, Haiming and Yang, Jianxiao and others},
  journal={arXiv preprint arXiv:2503.20314},
  year={2025}
}

@misc{aigc_apps_VideoX_Fun_2026,
  author = {aigc-apps},
  title = {VideoX-Fun: A Video Generation Pipeline for Diffusion Transformer},
  year = {2026},
  publisher = {GitHub},
  url = {https://github.com/aigc-apps/VideoX-Fun}
}

@inproceedings{cheng2022masked,
  title={Masked-attention mask transformer for universal image segmentation},
  author={Cheng, Bowen and Misra, Ishan and Schwing, Alexander G and Kirillov, Alexander and Girdhar, Rohit},
  booktitle={2022 IEEE/CVF Conference on Computer Vision and Pattern Recognition (CVPR)},
  pages={1280--1289},
  year={2022},
  organization={IEEE}
}

@article{wang2026moge,
  title={Moge-2: Accurate monocular geometry with metric scale and sharp details},
  author={Wang, Ruicheng and Xu, Sicheng and Dong, Yue and Deng, Yu and Xiang, Jianfeng and Lv, Zelong and Sun, Guangzhong and Tong, Xin and Yang, Jiaolong},
  journal={Advances in Neural Information Processing Systems},
  volume={38},
  pages={35928--35959},
  year={2026}
}

@article{yang2024depth,
  title={Depth anything v2},
  author={Yang, Lihe and Kang, Bingyi and Huang, Zilong and Zhao, Zhen and Xu, Xiaogang and Feng, Jiashi and Zhao, Hengshuang},
  journal={Advances in neural information processing systems},
  volume={37},
  pages={21875--21911},
  year={2024}
}

@inproceedings{godard2019digging,
  title={Digging into self-supervised monocular depth estimation},
  author={Godard, Cl{\'e}ment and Mac Aodha, Oisin and Firman, Michael and Brostow, Gabriel J},
  booktitle={Proceedings of the IEEE/CVF international conference on computer vision},
  pages={3828--3838},
  year={2019}
}

@article{zhou2018stereo,
  title={Stereo magnification: Learning view synthesis using multiplane images},
  author={Zhou, Tinghui and Tucker, Richard and Flynn, John and Fyffe, Graham and Snavely, Noah},
  journal={arXiv preprint arXiv:1805.09817},
  year={2018}
}

@inproceedings{ling2024dl3dv,
  title={Dl3dv-10k: A large-scale scene dataset for deep learning-based 3d vision},
  author={Ling, Lu and Sheng, Yichen and Tu, Zhi and Zhao, Wentian and Xin, Cheng and Wan, Kun and Yu, Lantao and Guo, Qianyu and Yu, Zixun and Lu, Yawen and others},
  booktitle={2024 IEEE/CVF Conference on Computer Vision and Pattern Recognition (CVPR)},
  pages={22160--22169},
  year={2024},
  organization={IEEE}
}

@article{zhou2025omniworld,
  title={Omniworld: A multi-domain and multi-modal dataset for 4d world modeling},
  author={Zhou, Yang and Wang, Yifan and Zhou, Jianjun and Chang, Wenzheng and Guo, Haoyu and Li, Zizun and Ma, Kaijing and Li, Xinyue and Wang, Yating and Zhu, Haoyi and others},
  journal={arXiv preprint arXiv:2509.12201},
  year={2025}
}

@article{huang2025vipe,
  title={Vipe: Video pose engine for 3d geometric perception},
  author={Huang, Jiahui and Zhou, Qunjie and Rabeti, Hesam and Korovko, Aleksandr and Ling, Huan and Ren, Xuanchi and Shen, Tianchang and Gao, Jun and Slepichev, Dmitry and Lin, Chen-Hsuan and others},
  journal={arXiv preprint arXiv:2508.10934},
  year={2025}
}

@inproceedings{karaev2025cotracker3,
  title={CoTracker3: Simpler and Better Point Tracking by Pseudo-Labeling Real Videos},
  author={Karaev, Nikita and Makarov, Yuri and Wang, Jianyuan and Neverova, Natalia and Vedaldi, Andrea and Rupprecht, Christian},
  booktitle={2025 IEEE/CVF International Conference on Computer Vision (ICCV)},
  pages={1--10},
  year={2025},
  organization={IEEE}
}

@article{unterthiner2018towards,
  title={Towards accurate generative models of video: A new metric \& challenges},
  author={Unterthiner, Thomas and Van Steenkiste, Sjoerd and Kurach, Karol and Marinier, Raphael and Michalski, Marcin and Gelly, Sylvain},
  journal={arXiv preprint arXiv:1812.01717},
  year={2018}
}

@inproceedings{zheng2026versecrafter,
  title={Versecrafter: Dynamic realistic video world model with 4d geometric control},
  author={Zheng, Sixiao and Yin, Minghao and Hu, Wenbo and Li, Xiaoyu and Shan, Ying and Fu, Yanwei},
  booktitle={Proceedings of the IEEE/CVF Conference on Computer Vision and Pattern Recognition},
  pages={40277--40290},
  year={2026}
}

@article{gao2026advancing,
  title={Advancing open-source world models},
  author={Gao, Zelin and Wang, Qiuyu and Zeng, Yanhong and Zhu, Jiapeng and Cheng, Ka Leong and Li, Yixuan and Wang, Hanlin and Xu, Yinghao and Ma, Shuailei and Chen, Yihang and others},
  journal={arXiv preprint arXiv:2601.20540},
  year={2026}
}

@article{zhang2026generative,
  title={Generative Cinematographer: Composing Camera and Object Motion in 3D},
  author={Zhang, Jiahan and Yang, Chaohao and Guruprasad, Namitha and Banerjee, Vivekjyoti and Nguyen, Trong-Tung and Yuille, Alan and Bhattad, Anand},
  journal={arXiv preprint arXiv:2610.02180},
  year={2026}
}

@article{vu2026unicamo,
  title={UniCaMo: Unified Camera and Motion Control for Video Diffusion Models},
  author={Vu, Long and Ngo, Tan and Karnewar, Animesh and Habibian, Amir and Hua, Binh-Son and Bui, Hung and Nguyen, Minh Hoai and Nguyen, Phong},
  journal={arXiv preprint arXiv:2611.00810},
  year={2026}
}

@article{ma2026dynatokens,
  title={DynaTokens: Teaching Dynamics to Camera-Controlled Video Models at Test Time},
  author={Ma, Ziqi and Chen, Hongqiao and Gkioxari, Georgia},
  journal={arXiv preprint arXiv:2609.35704},
  year={2026}
}

@article{song2026worldforge,
  title={WorldForge V2: Eliciting Camera-Trajectory Alignment in Video Diffusion Models},
  author={Song, Chenxi and Yang, Yanming and Zhao, Tong and Li, Ruibo and Zhou, Joey Tianyi and Zhang, Chi},
  journal={arXiv preprint arXiv:2610.31640},
  year={2026}
}

@article{jin2026crepe,
  title={CRePE: Curved Ray Expectation Positional Encoding for Unified-Camera-Controlled Video Generation},
  author={Jin, Seonghyun and Kim, Youngmin and Park, Sunwoo and Ye, Jong Chul},
  journal={arXiv preprint arXiv:2605.12938},
  year={2026}
}

@article{lee2026mvtrack4gen,
  title={MVTrack4Gen: Multi-View Point Tracking as Geometric Supervision for 4D Video Generation},
  author={Lee, JoungBin and Jung, Jaewoo and Lee, Jongmin and Kim, Tongmin and Kim, Hyunsung and Narihira, Takuya and Fukuda, Kazumi and Koo, Jahyeok and Han, Jisang and Mitsufuji, Yuki and others},
  journal={arXiv preprint arXiv:2606.26087},
  year={2026}
}

@article{huang2512much,
  title={How much 3D do video foundation models encode?,(2025)},
  author={Huang, Z and Li, X and Lv, Z and Rehg, JM},
  journal={arXiv preprint arXiv:2512.19949}
}

@inproceedings{wu2026geometry,
  title={Geometry forcing: Marrying video diffusion and 3d representation for consistent world modeling},
  author={Wu, Haoyu and Wu, Diankun and He, Tianyu and Guo, Junliang and Ye, Yang and Duan, Yueqi and Bian, Jiang},
  booktitle={International Conference on Learning Representations},
  volume={2026},
  pages={119186--119209},
  year={2026}
}

@article{danier2025view,
  title={View-consistent diffusion representations for 3d-consistent video generation},
  author={Danier, Duolikun and Gao, Ge and McDonagh, Steven and Li, Changjian and Bilen, Hakan and Mac Aodha, Oisin},
  journal={arXiv preprint arXiv:2511.18991},
  year={2025}
}

@article{huang2025jog3r,
  title={Jog3r: Towards 3d-consistent video generators},
  author={Huang, Chun-Hao Paul and Mitra, Niloy and Jeong, Hyeonho and Yoon, Jae Shin and Ceylan, Duygu},
  journal={arXiv preprint arXiv:2501.01409},
  year={2025}
}

@inproceedings{dai2026fantasyworld,
  title={Fantasyworld: Geometry-consistent world modeling via unified video and 3d prediction},
  author={Dai, Yixiang and Jiang, Fan and Wang, Chiyu and Xu, Mu and Qi, Yonggang},
  booktitle={International Conference on Learning Representations},
  volume={2026},
  pages={103603--103622},
  year={2026}
}

@article{kiruga2026ugg,
  title={UGG: Unified Generative Geometry Model},
  author={Kiruga, Amani and Li, Zhiyi and Cai, Ruojin and Lillemark, Hansen and Wu, Xiaoshan and Tewari, Ayush and Du, Yilun},
  journal={arXiv preprint arXiv:2611.14440},
  year={2026}
}

@inproceedings{zhang2025world,
  title={World-consistent video diffusion with explicit 3d modeling},
  author={Zhang, Qihang and Zhai, Shuangfei and Martin, Miguel Angel Bautista and Miao, Kevin and Toshev, Alexander and Susskind, Joshua and Gu, Jiatao},
  booktitle={Proceedings of the IEEE/CVF Conference on Computer Vision and Pattern Recognition},
  pages={21685--21695},
  year={2025}
}

@inproceedings{yu2023long,
  title={Long-term photometric consistent novel view synthesis with diffusion models},
  author={Yu, Jason J and Forghani, Fereshteh and Derpanis, Konstantinos G and Brubaker, Marcus A},
  booktitle={Proceedings of the IEEE/CVF International Conference on Computer Vision},
  pages={7094--7104},
  year={2023}
}

@article{heusel2017gans,
  title={Gans trained by a two time-scale update rule converge to a local nash equilibrium},
  author={Heusel, Martin and Ramsauer, Hubert and Unterthiner, Thomas and Nessler, Bernhard and Hochreiter, Sepp},
  journal={Advances in neural information processing systems},
  volume={30},
  year={2017}
}

@article{lipman2022flow,
  title={Flow matching for generative modeling},
  author={Lipman, Yaron and Chen, Ricky TQ and Ben-Hamu, Heli and Nickel, Maximilian and Le, Matt},
  journal={arXiv preprint arXiv:2210.02747},
  year={2022}
}

@article{radford2021learning,
  title={Learning transferable visual models from natural language supervision},
  author={Radford, A},
  journal={arXiv preprint arXiv:2103.00020},
  year={2021}
}

@article{lowe2004distinctive,
  title={Distinctive image features from scale-invariant keypoints},
  author={Lowe, David G},
  journal={International journal of computer vision},
  volume={60},
  number={2},
  pages={91--110},
  year={2004},
  publisher={Springer}
}

@inproceedings{teed2020raft,
  author    = {Teed, Zachary and Deng, Jia},
  title     = {{RAFT}: Recurrent All-Pairs Field Transforms for Optical Flow},
  booktitle = {European Conference on Computer Vision (ECCV)},
  pages     = {402--419},
  year      = {2020}
}

@article{ranftl2022midas,
  author  = {Ranftl, Ren{\'e} and Lasinger, Katrin and Hafner, David and Schindler, Konrad and Koltun, Vladlen},
  title   = {Towards Robust Monocular Depth Estimation: Mixing Datasets for Zero-Shot Cross-Dataset Transfer},
  journal = {IEEE Transactions on Pattern Analysis and Machine Intelligence},
  volume  = {44},
  number  = {3},
  pages   = {1623--1637},
  year    = {2022}
}

@inproceedings{loshchilov2019adamw,
  author    = {Loshchilov, Ilya and Hutter, Frank},
  title     = {Decoupled Weight Decay Regularization},
  booktitle = {International Conference on Learning Representations (ICLR)},
  year      = {2019}
}

@misc{qwen35,
  author = {{Qwen Team}},
  title  = {{Qwen3.5}: Towards Native Multimodal Agents},
  year   = {2026},
  howpublished = {\url{https://huggingface.co/Qwen/Qwen3.5-9B}}
}

@article{zheng2024cami2v,
  author  = {Zheng, Guangcong and Li, Teng and Jiang, Rui and Lu, Yehao and Wu, Tao and Li, Xi},
  title   = {{CamI2V}: Camera-Controlled Image-to-Video Diffusion Model},
  journal = {arXiv preprint arXiv:2410.15957},
  year    = {2024}
}

@inproceedings{bochkovskii2025depthpro,
  author    = {Bochkovskii, Aleksei and Delaunoy, Ama{\"e}l and Germain, Hugo and Santos, Marcel and Zhou, Yichao and Richter, Stephan R. and Koltun, Vladlen},
  title     = {Depth Pro: Sharp Monocular Metric Depth in Less Than a Second},
  booktitle = {International Conference on Learning Representations (ICLR)},
  year      = {2025}
}

@article{wang2004ssim,
  author  = {Wang, Zhou and Bovik, Alan C. and Sheikh, Hamid R. and Simoncelli, Eero P.},
  title   = {Image Quality Assessment: From Error Visibility to Structural Similarity},
  journal = {IEEE Transactions on Image Processing},
  volume  = {13},
  number  = {4},
  pages   = {600--612},
  year    = {2004}
}

@inproceedings{zhang2018lpips,
  author    = {Zhang, Richard and Isola, Phillip and Efros, Alexei A. and Shechtman, Eli and Wang, Oliver},
  title     = {The Unreasonable Effectiveness of Deep Features as a Perceptual Metric},
  booktitle = {IEEE/CVF Conference on Computer Vision and Pattern Recognition (CVPR)},
  pages     = {586--595},
  year      = {2018}
}

@inproceedings{carreira2017i3d,
  author    = {Carreira, Jo{\~a}o and Zisserman, Andrew},
  title     = {Quo Vadis, Action Recognition? {A} New Model and the {Kinetics} Dataset},
  booktitle = {IEEE Conference on Computer Vision and Pattern Recognition (CVPR)},
  pages     = {6299--6308},
  year      = {2017}
}
}

\clearpage
\maketitlesupplementary
\appendix
\renewcommand{\dblfloatpagefraction}{0.7}  

\noindent In this Supplementary we show more visual results (\cref{sec:supp_visual}), full circles made of several clips (\cref{sec:supp_circle}), a failure case (\cref{sec:supp_failure}), and give more details about the implementation of \paper (\cref{sec:supp_impl}) and the evaluation protocol (\cref{sec:supp_eval}). Videos that compare \paper with different baselines on clips of the four evaluation benchmarks are on the \href{https://ahmedbourouis.github.io/VideoSRC/}{project page}.

\section{Visual results}
\label{sec:supp_visual}

\begin{figure*}[p]
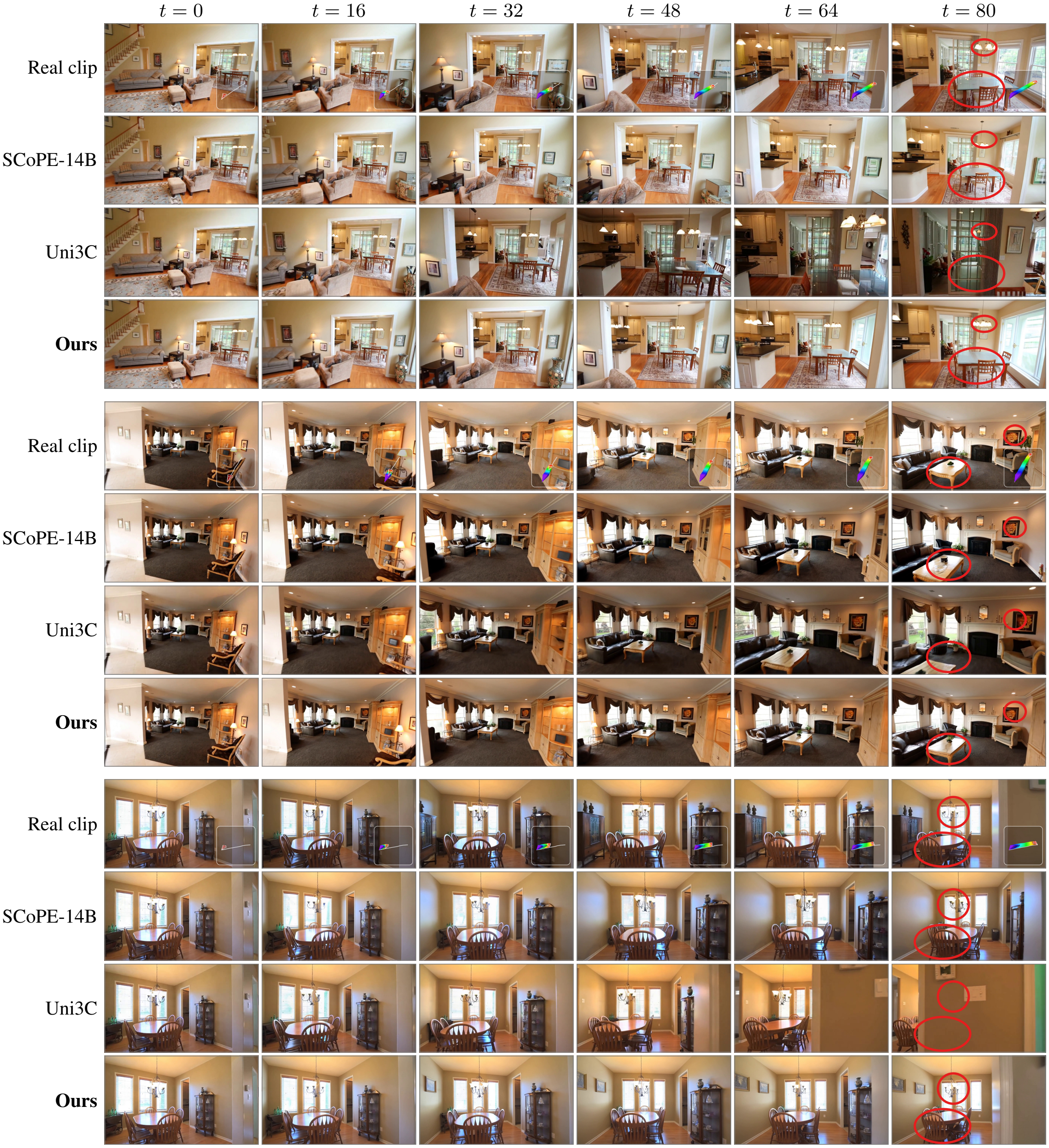

\centering
\begin{minipage}{0.97\linewidth}
\begin{tikzpicture}
\node[anchor=south west,inner sep=0pt,outer sep=0.2pt,minimum width=\linewidth] (img) at (0,0) {\phantom{\resizebox{\linewidth}{!}{\rule{2981pt}{3272pt}}}};
\begin{scope}[x={(img.south east)},y={(img.north west)}]
\input{fig/supp_results_re10k_v2_tiles}
\input{fig/supp_results_re10k_v2_labels}
\end{scope}
\end{tikzpicture}
\end{minipage}
\caption{%
\textbf{Qualitative comparison} on RealEstate10K, frames $t = 0, 16, 32, 48, 64$ and $80$.
Every model receives the first frame of the real clip and its camera path.
Red circles mark the same places in all four rows of the last frame, around objects of the real clip.
Top: the camera walks into the dining area. Uni3C replaces the glass table and its chairs with a glass partition and SCoPE-14B ends farther from the table. \paper keeps the table, the chairs and the lamp above them in place.
Middle: Uni3C moves too far toward the fireplace, so the coffee table drops out of the bottom of the frame. SCoPE-14B also ends too close to the table. \paper keeps the table and the painting where the real clip has them.
Bottom: the camera moves sideways through the dining room. Uni3C turns into the wall and loses the room and SCoPE-14B moves less (the glass cabinet on the right stays in view). \paper keeps the chandelier, the window and the table in place.
Areas that the first frame doesn't show are generated by every model and doesn't need to match the real clip.
}
\label{fig:supp_results_re10k}
\end{figure*}

\begin{figure*}[p]
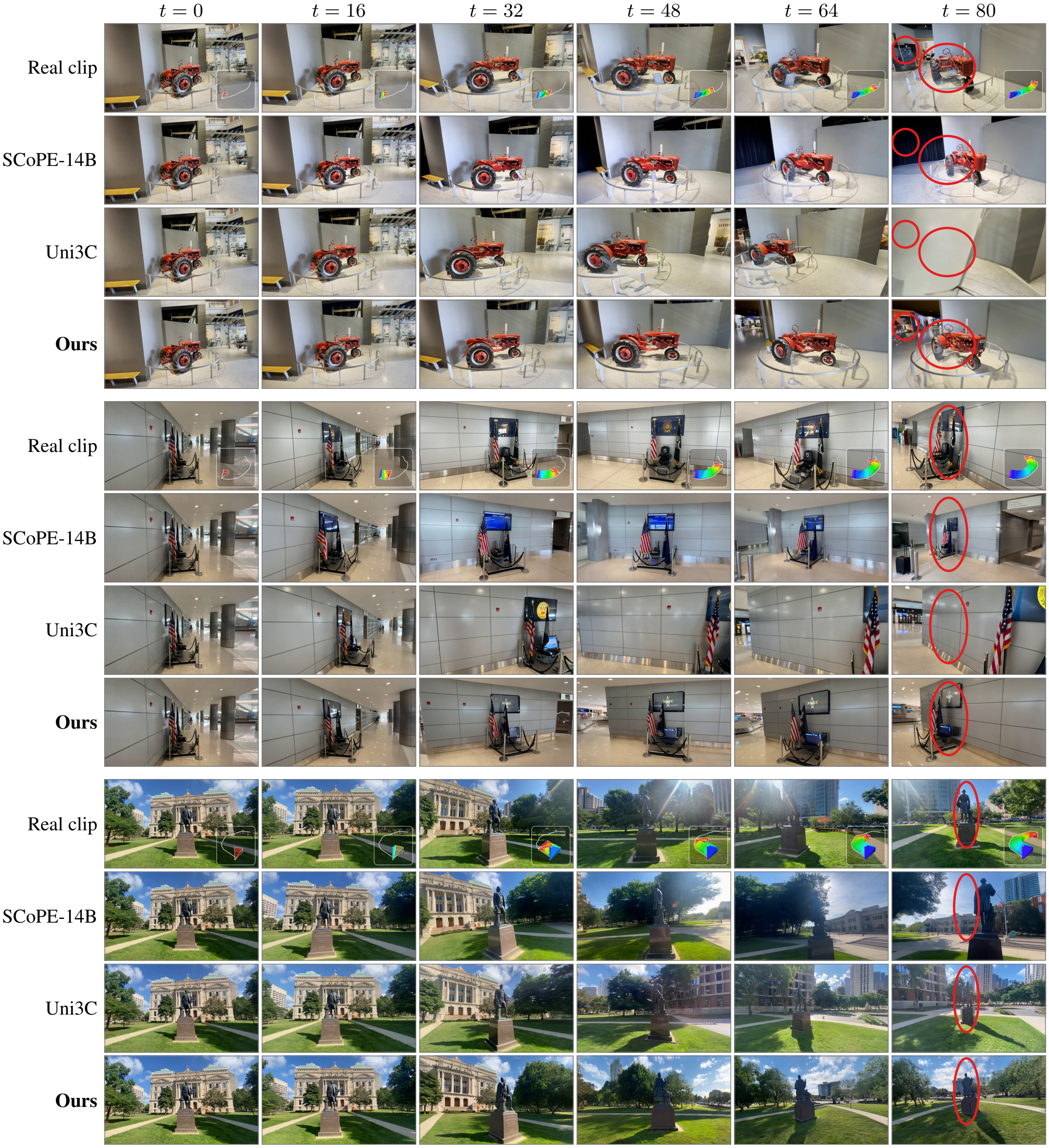

\centering
\begin{minipage}{0.97\linewidth}
\begin{tikzpicture}
\node[anchor=south west,inner sep=0pt,outer sep=0.2pt,minimum width=\linewidth] (img) at (0,0) {\phantom{\resizebox{\linewidth}{!}{\rule{2981pt}{3272pt}}}};
\begin{scope}[x={(img.south east)},y={(img.north west)}]
\input{fig/supp_results_dl3dv_v2_tiles}
\input{fig/supp_results_dl3dv_v2_labels}
\end{scope}
\end{tikzpicture}
\end{minipage}
\caption{%
\textbf{Qualitative comparison} on DL3DV, frames $t = 0, 16, 32, 48, 64$ and $80$.
Every model receives the first frame of the real clip and its camera path.
Red circles mark the same places in all four rows of the last frame, around objects of the real clip.
Top: the camera circles a tractor. Uni3C loses the tractor and ends on a blank wall and SCoPE-14B keeps the tractor but shows a dark curtain where the real clip opens onto the museum hall (top left). \paper keeps both.
Middle: the camera circles a display of flags and a chair in an airport hall. Uni3C turns the wrong way and ends on the wall with one flag at the edge, and SCoPE-14B ends farther away. \paper keeps the display, its flags and the chair in place, slightly farther away than the real clip.
Bottom: the camera circles behind a statue. SCoPE-14B ends far too close, so the statue fills the frame. Uni3C and \paper keep its place and size.
Areas that the first frame doesn't show are generated by every model and doesn't need to match the real clip.
}
\label{fig:supp_results_dl3dv}
\end{figure*}

\begin{figure*}[p]
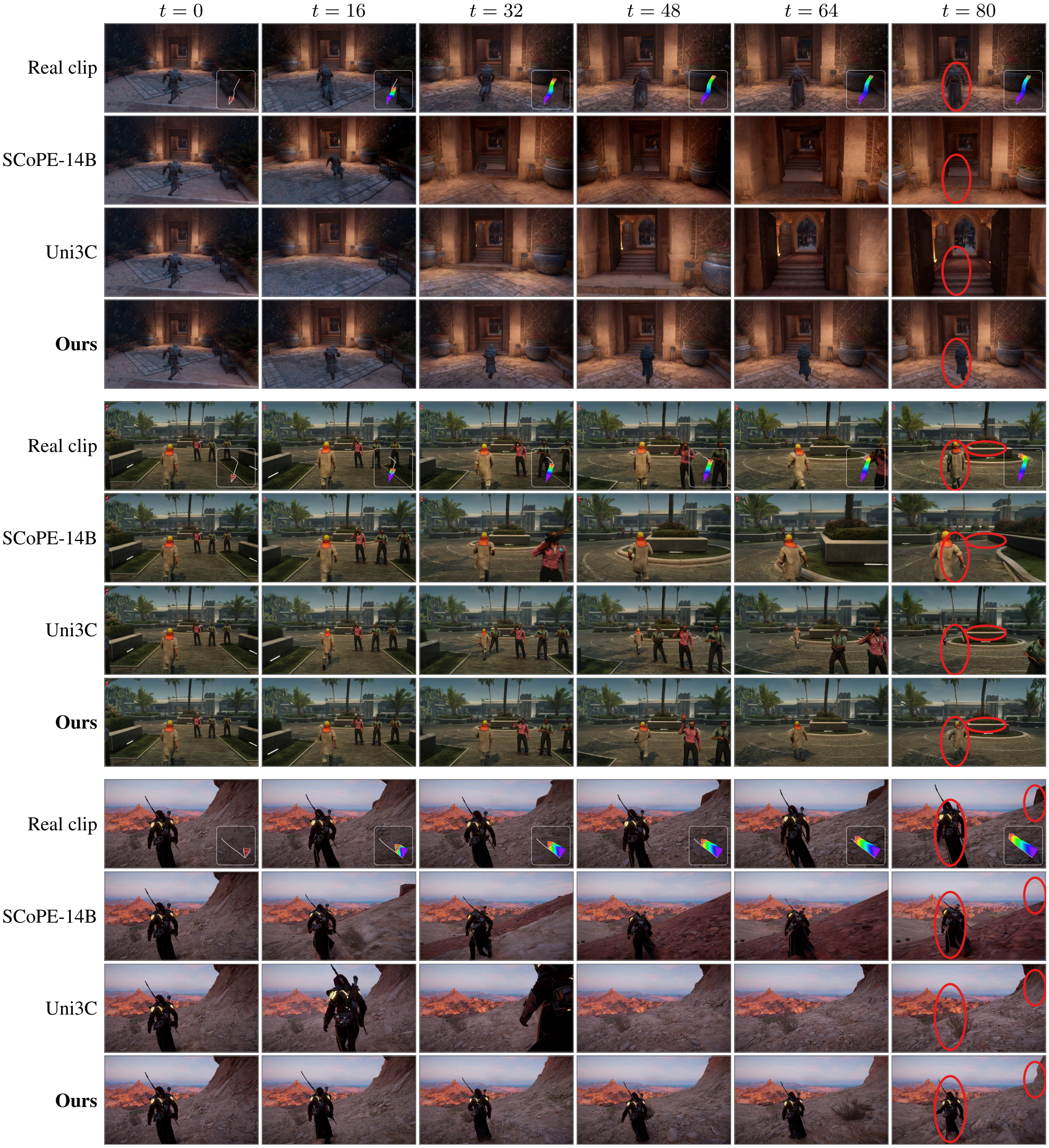

\centering
\begin{minipage}{0.97\linewidth}
\begin{tikzpicture}
\node[anchor=south west,inner sep=0pt,outer sep=0.2pt,minimum width=\linewidth] (img) at (0,0) {\phantom{\resizebox{\linewidth}{!}{\rule{2981pt}{3272pt}}}};
\begin{scope}[x={(img.south east)},y={(img.north west)}]
\input{fig/supp_results_omniworld_v2_tiles}
\input{fig/supp_results_omniworld_v2_labels}
\end{scope}
\end{tikzpicture}
\end{minipage}
\caption{%
\textbf{Qualitative comparison} on OmniWorld-Game, frames $t = 0, 16, 32, 48, 64$ and $80$.
Every model receives the first frame of the real clip and its camera path.
Red circles mark the same places in all four rows of the last frame, around objects of the real clip.
Top: the camera follows a character toward a doorway. Both SCoPE-14B and Uni3C lose the character. \paper keeps the character in front of the doorway.
Middle: the camera follows the character with the orange thingy behind him. Uni3C stays behind and lets him walk away, and SCoPE-14B ends closer to him, with the round-about moved to the right edge. \paper keeps the man and the round-about behind the character in place.
Bottom: the camera follows a character down a rocky slope. Uni3C loses the character, who leaves the frame by $t = 32$. SCoPE-14B keeps the character but turns the rock wall on the right into an open slope. \paper keeps both.
Areas that the first frame doesn't show are generated by every model and doesn't need to match the real clip.
}
\label{fig:supp_results_omniworld}
\end{figure*}

\begin{figure*}[p]
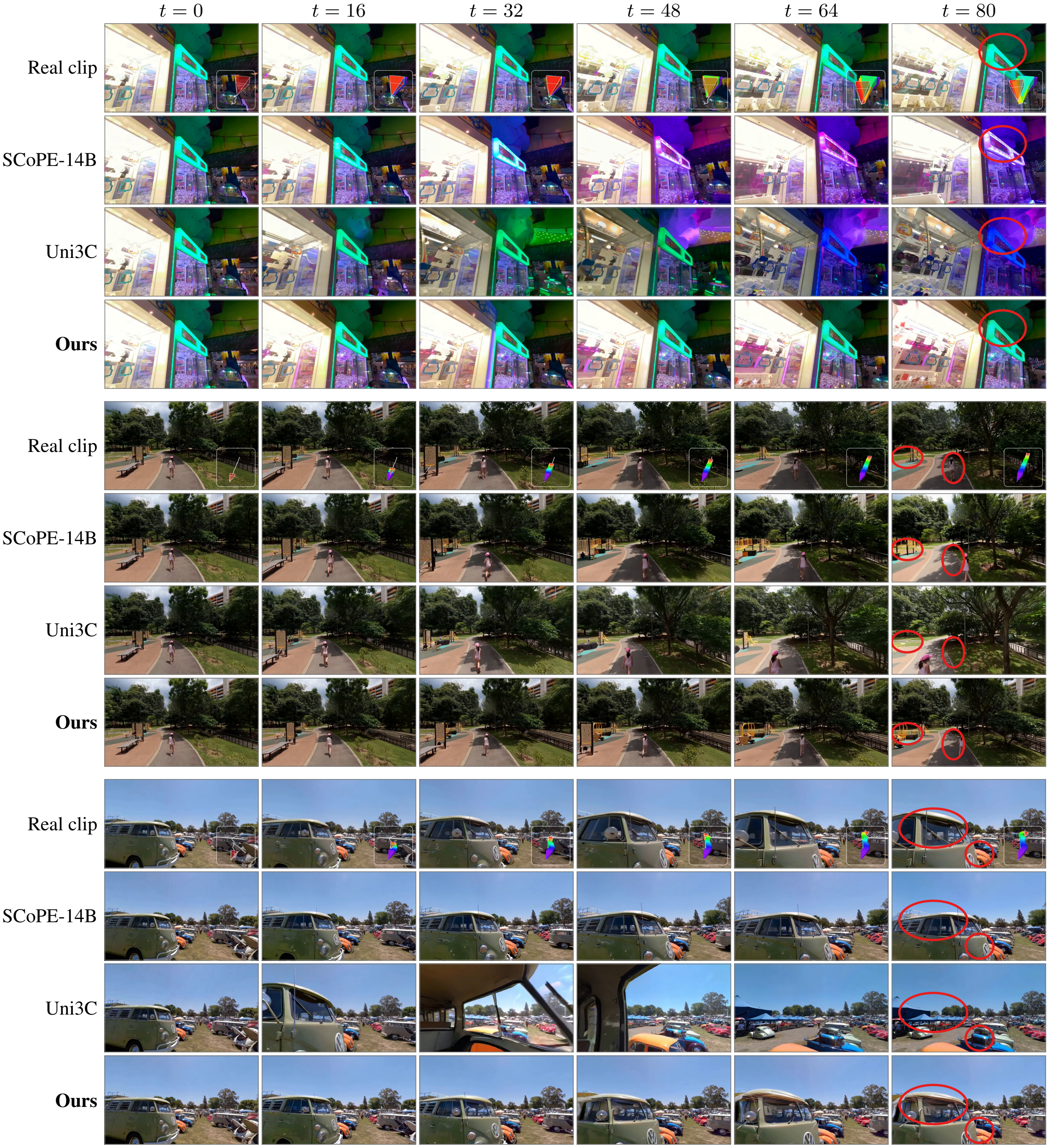

\centering
\begin{minipage}{0.97\linewidth}
\begin{tikzpicture}
\node[anchor=south west,inner sep=0pt,outer sep=0.2pt,minimum width=\linewidth] (img) at (0,0) {\phantom{\resizebox{\linewidth}{!}{\rule{2981pt}{3272pt}}}};
\begin{scope}[x={(img.south east)},y={(img.north west)}]
\input{fig/supp_results_panshot_v2_tiles}
\input{fig/supp_results_panshot_v2_labels}
\end{scope}
\end{tikzpicture}
\end{minipage}
\caption{%
\textbf{Qualitative comparison} on PanShot, frames $t = 0, 16, 32, 48, 64$ and $80$.
Every model receives the first frame of the real clip and its camera path.
Red circles mark the same places in all four rows of the last frame, around objects of the real clip.
Top: the camera turns in a game arcade. SCoPE-14B and Uni3C turn the green light of the claw machine purple and blue and tint the whole scene. \paper keeps the green light and the shape of the machine.
Middle: the camera follows a girl along a park path. Uni3C camera travels farther than the girl. SCoPE-14B and \paper keep her ahead of the camera, near her real distance while \paper better preverse the playground on the left.
Bottom: the camera walks along a van toward its front. Uni3C passes through the van and ends in the car park, and SCoPE-14B stays back and still shows the whole side of the van. \paper reaches the front of the van, with the round badge and the orange car where the real clip has them.
Areas that the first frame doesn't show are generated by every model and doesn't need to match the real clip.
}
\label{fig:supp_results_panshot}
\end{figure*}

\cref{fig:supp_results_re10k,fig:supp_results_dl3dv,fig:supp_results_omniworld,fig:supp_results_panshot} show three test clips of each benchmark and compares with Uni3C \cite{cao2025uni3c} and SCoPE-14B \cite{yin2026scope}.

\section{A Full Circle from Several Clips}
\label{sec:supp_circle}

\begin{figure*}[t]
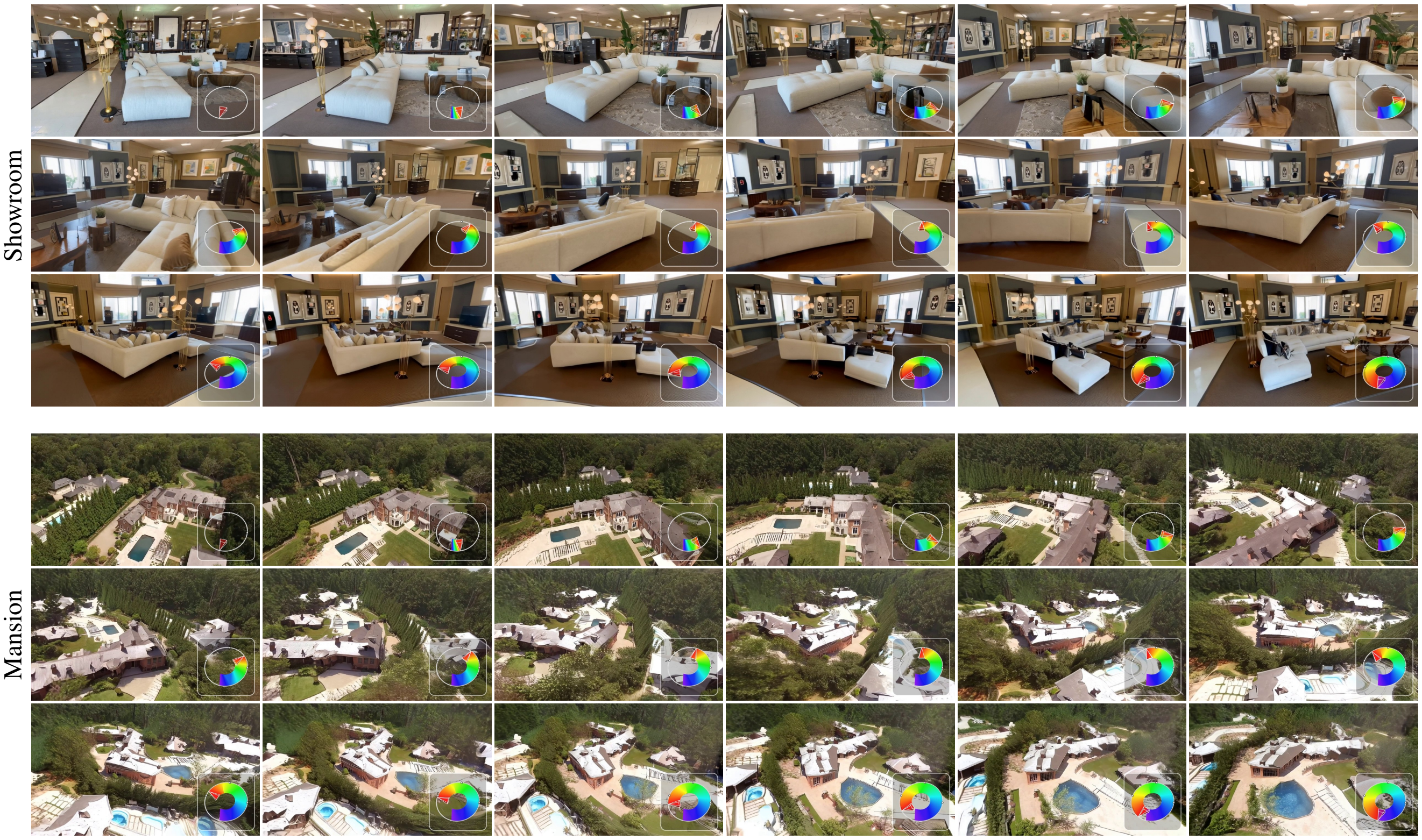

\centering
\begin{tikzpicture}
\node[anchor=south west,inner sep=0pt,outer sep=0pt,minimum width=\linewidth] (img) at (0,0) {\phantom{\resizebox{\linewidth}{!}{\rule{2588pt}{1514pt}}}};
\begin{scope}[x={(img.south east)},y={(img.north west)}]
\input{fig/supp_circle_v3_tiles}
\input{fig/supp_circle_v3_labels}
\end{scope}
\end{tikzpicture}
\caption{%
\textbf{A full circle from four clips.} The camera circles an object by \SI{360}{\degree} in four clips of \SI{90}{\degree}. Each clip starts from the last frame of the one before. We show 18 of the 321 frames of each circle in reading order. The requested camera path is at the bottom right. The generated frames stay sharp through all four clips. Each clip sees only its own first frame, so the parts of the scene that come into view are newly generated and the last frame does not yet return to the first image.
}
\label{fig:supp_circle}
\end{figure*}

One clip of 81 frames can only show what a single rendered frame covers, and the main text leaves longer paths to future work. Here we show a first, simple step in that direction: chaining several clips. The last frame of a clip becomes the first frame of the next, and the model predicts a new depth map from it. \cref{fig:supp_circle} shows two circles of \SI{360}{\degree} around an object, each made of four clips of \SI{90}{\degree}. The first image of the showroom is the first frame of a DL3DV test clip, and that of the mansion is the first frame of a RealEstate10K test clip. 

The camera stays on the requested circle in all four clips, and the frames stay sharp. Each clip sees only its own first frame, so the parts of the scene that come into view are newly generated and the circle does not yet close on the first image. Keeping what was generated earlier is the part we leave to future work.

\section{Failure Case: an Image that Implies a Moving Camera}
\label{sec:supp_failure}

\begin{figure}[t]
\centering
\includegraphics[width=\linewidth]{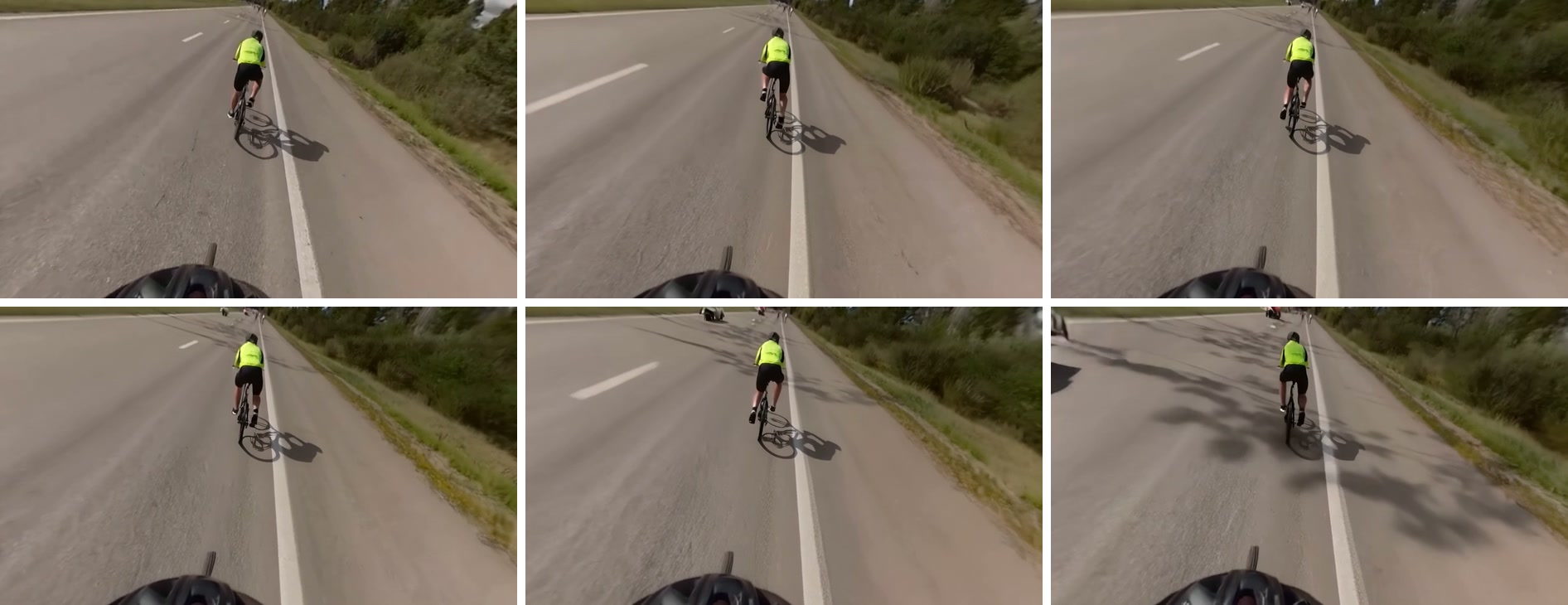}
\caption{%
\textbf{Failure case: the image implies a moving camera.} A headcam view of a rider who follows a cyclist, frames $t = 0, 16, 32$ (top) and $48, 64, 80$ (bottom) of the video that \paper generates for a static camera. The camera should stay still. Instead it keeps travelling along the road behind the cyclist: the lane marks on the left change place from frame to frame, and the shadows of new trees come into view in the last frame.
}
\label{fig:supp_failure}
\end{figure}

Under a static camera, every rendered frame is the first frame without its moving objects, and this is what keeps the background still. It can fail when the input image itself tells the model that the camera is moving. \cref{fig:supp_failure} shows such a case: a headcam view of a rider who follows a cyclist on a road. We ask for a static camera, but the road keeps passing under the camera, as it would in a video taken from a bicycle. The model follows the motion that the image implies instead of the request.

\section{Implementation Details}
\label{sec:supp_impl}

\subsection{Camera adapters}
\label{sec:supp_adapters}

Our backbone is Wan2.1-Fun-14B-InP~\cite{aigc_apps_VideoX_Fun_2026}, a video DiT with 40 transformer blocks. It stays frozen. We add one camera adapter to each of 24 blocks (blocks 1 to 12 and 17 to 28). An adapter is a self-attention layer over all the tokens of the video, and its attention uses the projective positional encoding of~\cite{li2026cameras}, computed from the camera of each frame relative to the first frame. The output of the adapter is added to the output of its block. Its last layer starts at zero, so training starts from the backbone. Together the adapters have 315M parameters, about 2\% of the backbone.

\subsection{Camera-Aware Depth Head}
\label{sec:supp_cdh}

The CDH reads the first-frame tokens $\mathbf{h}_0$ of the DiT. To get them, we run the DiT once on a short window of 21 frames, from pure noise, with an empty caption and a camera that does not move, and stop at block 25. This pass takes about \SI{2}{\second} on one A100 GPU. The head $g_\phi$ is a small U-Net with 9.6M parameters. It takes $\mathbf{h}_0$ and the image $I_0$, and predicts a depth map $D_0$ and a validity map at $240 \times 416$. Before rendering, $D_0$ is upsampled to the resolution of the video. Pixels that are not valid, or that lie on a depth edge, are not rendered.

\subsection{Depth loss}
\label{sec:supp_loss}

In practice the terms of the depth loss are weighted, and a small smoothness regulariser is added:
\begin{equation}
\mathcal{L}_{\text{depth}} = \mathcal{L}_{\text{photo}} + \mathcal{L}_{\text{shape}} + 0.5\,\mathcal{L}_{\text{valid}} + 0.001\,\mathcal{L}_{\text{smooth}} ,
\end{equation}
where $\mathcal{L}_{\text{smooth}}$ is the edge-aware smoothness of~\cite{godard2019digging}.

$\mathcal{L}_{\text{photo}}$ compares $I_0$ with five later frames of the clip (frames 10, 20, 40, 60 and 80) using SSIM~\cite{wang2004ssim} and an L1 error, and keeps the smallest error per pixel, as in~\cite{godard2019digging}. Pixels on moving objects (\cref{sec:supp_drm}) are left out. $\mathcal{L}_{\text{shape}}$ compares $\log D_0$ with the depth of the teacher~\cite{wang2026moge} for $I_0$, after removing the difference of scale between the two, on the values and on their image gradients~\cite{ranftl2022midas}. $\mathcal{L}_{\text{valid}}$ is a binary cross-entropy with the validity mask of the teacher.

In the joint stage the depth loss is weighted by $\lambda_{\text{depth}} = 0.149$. We choose this value so that the two losses give gradients of the same size on the adapters when the stage starts, and keep it constant.

\subsection{Rendering and Dynamic-Region Masking}
\label{sec:supp_drm}

\noindent\textbf{Rendering}
Every pixel of $I_0$ with a depth is lifted to 3D and projected into each frame of the target trajectory, where a depth buffer keeps the nearest point. We fill no holes: the pixels that receive no point stay unknown, and the model generates them. The first frame is the input image.

\noindent\textbf{Moving objects}
We segment $I_0$ with Mask2Former~\cite{cheng2022masked} and take as $\mathbf{s}_0$ all the people, vehicles and animals, slightly dilated. The selection is by class, so a parked car is removed as well. When the image has no such object, nothing is masked. About a third of the training clips have a mask, most of them in OmniWorld-Game and PanShot.

\noindent\textbf{Rendered frames during training}
During training the frames are rendered in the same way, but from the depth of the teacher~\cite{wang2026moge}. Its scale is fitted for each clip: we keep the scale for which the motion of the pixels under the cameras of the clip is closest to the optical flow~\cite{teed2020raft} of the video.

\subsection{Training}
\label{sec:supp_training}

\begin{table}[t]
\centering
\small
\setlength{\tabcolsep}{4pt}
\caption{\textbf{Training data.} Clips of 81 frames at $480 \times 832$.}
\label{tab:supp_data}
\begin{tabular}{lrl}
\toprule
\textbf{Dataset} & Clips & Sources \\
\midrule
RealEstate10K~\cite{zhou2018stereo} & 43{,}109 & 5{,}191 videos \\
OmniWorld-Game~\cite{zhou2025omniworld} & 21{,}077 & 395 scenes \\
PanShot~\cite{zhang2026unified} & 11{,}307 & 996 videos \\
DL3DV~\cite{ling2024dl3dv} & 3{,}744 & 3{,}744 scenes \\
\midrule
Total & 79{,}237 & \\
\bottomrule
\end{tabular}
\end{table}

\begin{table}[t]
\centering
\small
\setlength{\tabcolsep}{3pt}
\caption{\textbf{Training stages.} Batch sizes are in clips (stage 1) and in first frames (stage 2); stage 3 uses 32 of each per update.}
\label{tab:supp_stages}
\begin{tabular}{llccc}
\toprule
\textbf{Stage} & Trained & Updates & Batch & Learning rate \\
\midrule
1 Camera & adapters & 3{,}000 & 24 & $2{\times}10^{-4}$ \\
2 Depth & CDH & 20{,}800 & 8 & $1{\times}10^{-4}$ \\
        & CDH, adapters & 2{,}000 & 8 & $2{\times}10^{-5}$ \\
3 Joint & CDH, adapters & 525 & 32 + 32 & $2{\times}10^{-5}$ \\
\bottomrule
\end{tabular}
\end{table}

\noindent\textbf{Data}
\cref{tab:supp_data} lists the training clips. Each clip has 81 frames at $480 \times 832$ and one camera per frame. OmniWorld-Game and PanShot come with captions; for RealEstate10K and DL3DV a vision-language model~\cite{qwen35} writes one from the first frame. We drop the caption for 10\% of the clips. As in SCoPE~\cite{yin2026scope}, the translations are divided by the near depth of the clip. For PanShot the near depth comes with the dataset. For the other three datasets we compute it with the estimator released with SCoPE and multiply the translations by 1.12, a constant fixed before training that makes the two agree.

\noindent\textbf{Stages}
\cref{tab:supp_stages} gives the three stages. Stage 1 trains the adapters with $\mathcal{L}_{\text{FM}}$; the rendered frames and the masking are already in the input. Stage 2 brings in the CDH with $\mathcal{L}_{\text{depth}}$: we first fit it alone on the frozen DiT, and then train it together with the adapters. Stage 3 trains both jointly. Every update draws 32 clips for $\mathcal{L}_{\text{FM}}$ and 32 first frames for $\mathcal{L}_{\text{depth}}$, and the two gradients are added on the adapters with $\lambda_{\text{depth}}$. The depth loss uses 10{,}400 of the training clips, taken among those whose camera moves enough to give parallax.

\noindent\textbf{Optimisation}
We use AdamW~\cite{loshchilov2019adamw} with a weight decay of 0.01 on the adapters and $10^{-4}$ on the CDH, and clip the gradients at norm 1. The noise levels and the loss weight of $\mathcal{L}_{\text{FM}}$ are those of the backbone. We report the last checkpoint, without weight averaging. Training takes about 1{,}400 A100 GPU-hours in total, most of them in stage 1.

\subsection{Inference}
\label{sec:supp_inference}

Given one image, we predict $D_0$, find the moving objects, and render the frames along the target cameras. We then sample 81 frames at $480 \times 832$ with 50 steps and a classifier-free guidance scale of 5. One video takes about 16 minutes and 53\,GB of memory on one A100 GPU.


\section{Evaluation Protocol}
\label{sec:supp_eval}

\subsection{Test sets}
\label{sec:supp_testsets}

\begin{table}[t]
\centering
\small
\setlength{\tabcolsep}{3pt}
\caption{\textbf{Test sets.} No test clip shares a source video or a scene with our training data.}
\label{tab:supp_testsets}
\begin{tabular}{@{}lc>{\raggedright\arraybackslash}p{4.2cm}@{}}
\toprule
\textbf{Benchmark} & Clips & Source and selection \\
\midrule
RealEstate10K~\cite{zhou2018stereo} & 200 & Public 1{,}000-clip test list of CamI2V~\cite{zheng2024cami2v}; the first 200 clips, in a fixed order, that have 161 camera rows, a video we could fetch and a path of at least 0.3 near depths \\
DL3DV~\cite{ling2024dl3dv} & 140 & The official DL3DV-140 benchmark scenes, frames 0 to 80 \\
OmniWorld-Game~\cite{zhou2025omniworld} & 168 & The public video-generation benchmark (187 clips) without the 19 clips whose scene is in our training data \\
PanShot~\cite{zhang2026unified} & 69 & The 272-clip test split of~\cite{zhang2026unified}, restricted to its pinhole clips \\
\bottomrule
\end{tabular}
\end{table}

\cref{tab:supp_testsets} lists the four test sets. Each real clip has 81 frames at $480 \times 832$ and plays at 16 frames per second. On PanShot we keep the pinhole clips because our renderer is a pinhole camera. Every method gets the same caption, written from the first frame by a vision-language model~\cite{qwen35}.

\subsection{Unit of the camera path}
\label{sec:supp_unit}

Following SCoPE~\cite{yin2026scope}, every test trajectory is given in units of the near depth of its clip: all translations are divided by it, so a translation of 1 moves the camera by the distance to the near part of the scene. We compute the near depth with the released estimator of SCoPE on the real clip. For 16 pairs of frames, five frames apart, the scene is triangulated from the optical flow~\cite{teed2020raft} and the cameras of the dataset, and the 25th percentile of its depth is taken; the near depth is the median over the pairs. No constant per dataset is used.

The unit is therefore measured on the real clip, its later frames included. It is part of the request that every method receives. What differs between the methods is how the depth they render with reaches this unit. Uni3C, Gen3C and Ours$^\dagger$ take the depth of an external estimator and need a scale for it (\cref{sec:supp_baselines}). \paper predicts its depth in this unit directly, because the CDH is trained against cameras that are expressed in it (\cref{sec:supp_loss}).

Our model is trained with translations in a fixed multiple of this unit (1.12, \cref{sec:supp_training}), so the test trajectories are converted to it with this one constant, the same for every clip of every benchmark. No scale is estimated for any clip.

\subsection{Camera metrics}
\label{sec:supp_metrics}

We estimate the cameras of every video with ViPE~\cite{huang2025vipe} on all 81 frames, with the intrinsics of the clip given and kept fixed. ViPE returned a trajectory for every video of every method.

\noindent\textbf{RotErr}
The requested and the estimated trajectory are each expressed relative to their own first camera. The error of a frame is the angle of $\mathbf{R}_{\text{req}}^{\top}\mathbf{R}_{\text{est}}$, and the error of a clip is its mean over frames 1 to 80.

\noindent\textbf{TransErr}
The camera positions of each trajectory are divided by their largest distance from the first camera. The error of a clip is the mean distance between the two normalised paths over frames 1 to 80. It compares the shape of the path, not its length.

\noindent\textbf{Travel}
The length of the path is measured in the image. CoTracker3~\cite{karaev2025cotracker3} tracks a $12 \times 20$ grid of points of the first frame. The displacement of a point is its mean distance from its first position over the frames in which it is visible, and the displacement $d$ of a video is the median over its points. Travel is $d$ of the generated video over $d$ of the real clip.

\noindent Every cell of the camera table is the median over the clips of the benchmark.

\subsection{Visual quality and 3D consistency}
\label{sec:supp_quality}

\noindent\textbf{FID and FVD}
FID uses the Inception features of every frame and FVD the I3D~\cite{carreira2017i3d} features of the 81 frames of each video. The reference is the set of real clips of the same benchmark.

\noindent\textbf{PSNR, SSIM and LPIPS}
For PSNR, SSIM~\cite{wang2004ssim} and LPIPS~\cite{zhang2018lpips}, each generated frame of the two static benchmarks is compared with the real frame of the same time step, and the values are averaged over the clips.

\noindent\textbf{Epi}
We match SIFT features~\cite{lowe2004distinctive} between the first frame and frames 20, 40, 60 and 80 (ratio test of 0.75, at least 50 matches). The error of a pair is the median Sampson distance of its matches to the epipolar geometry of the requested cameras, and the error of a clip is the median over its pairs. The table gives the median over the clips for which every method has a value.

\noindent\textbf{TSED}
Following~\cite{yu2023long}, a pair of neighbouring key frames (20 frames apart) is consistent when it has at least 10 matches whose median symmetric epipolar distance, under the requested cameras, is below 2 pixels. The score of a clip is its share of consistent pairs, and the table gives the mean over the 340 clips.

\subsection{Static-camera test}
\label{sec:supp_static}

The test uses 182 clips of the benchmarks that contain moving objects, 150 of OmniWorld-Game and 32 of PanShot. Each method gets the first frame, the caption and the seed of the clip, and the camera of the first frame for all 81 frames. We measure the optical flow over frames 0 to 40 in steps of four frames.

\emph{Background} is the mean flow of the image regions without a moving object, in pixels per frame, with the object masks of the segmenter of \cref{sec:supp_drm}. \emph{Hold} is the share of clips whose Background is below 0.1. \emph{Motion} is the motion of the objects in the generated video over that in the real clip, where the motion of the objects is the flow that remains after the motion of the video's own background is removed. Hold and Motion are measured on the 80 clips whose objects move in the real clip. Background and Motion are medians over the clips.

\subsection{Baselines}
\label{sec:supp_baselines}

\begin{table}[t]
\centering
\small
\setlength{\tabcolsep}{2pt}
\caption{\textbf{Baselines as run.} Steps and guidance scale of the sampler, and the frames each method generates. $^\dagger$ renders with the depth of an external estimator.}
\label{tab:supp_baselines}
\begin{tabular}{@{}llcl@{}}
\toprule
\textbf{Method} & Depth & Steps / scale & Frames \\
\midrule
SCoPE-14B~\cite{yin2026scope} & none & 50 / 5.0 & 81 \\
LingBot-World~\cite{gao2026advancing} & none & 70 / 5.0 & 81 \\
Fun-14B Control-Camera~\cite{aigc_apps_VideoX_Fun_2026} & none & 50 / 5.0 & 81 \\
\midrule
Uni3C$^\dagger$~\cite{cao2025uni3c} & Depth-Pro~\cite{bochkovskii2025depthpro} & 40 / 5.0 & 81 \\
Gen3C$^\dagger$~\cite{ren2025gen3c} & MoGe & 35 / 1.0 & 121 \\
\midrule
Ours$^\dagger$ & MoGe-2~\cite{wang2026moge} & 50 / 5.0 & 81 \\
Ours & own & 50 / 5.0 & 81 \\
\bottomrule
\end{tabular}
\end{table}

All baselines run from their public code and weights. Each one gets the same first frame, caption, cameras and seed, and makes one video per clip. \cref{tab:supp_baselines} gives their settings. Uni3C, Gen3C and LingBot-World use the sampler settings of their releases, SCoPE-14B those of its paper, and Fun-14B Control-Camera ours. All methods generate 81 frames at $480 \times 832$, except Gen3C, which generates 121 frames at $704 \times 1280$ that we resample to the same format. Methods that take camera intrinsics get those of the clip; the release of Gen3C estimates its own.

\noindent\textbf{Scale of the rendering-based baselines}
The trajectory-conditioned models take the cameras as they are. Uni3C, Gen3C and Ours$^\dagger$ render with the depth of their own estimator, which has no fixed relation to the unit of the trajectory, so each clip needs a scale. We set it from the first frame alone. The 5th percentile of the estimated depth of the first frame is mapped to $c / 1.12$ trajectory units, where $c$ is the median of this percentile over our training clips of the same dataset, measured in training units: 0.622 for RealEstate10K, 0.759 for DL3DV, 0.678 for OmniWorld-Game and 0.465 for PanShot. No test clip enters this rule. \paper uses no such rule: its depth is rendered as predicted.

\end{document}